\documentclass{datologyai}
\usepackage{needspace}

\definecolor{curatedblue}{HTML}{002ECF}
\definecolor{codestring}{HTML}{0E7490}
\definecolor{luxonegray}{HTML}{4A5568}
\ifPDFTeX
  \usepackage[scale=MatchLowercase]{inter}
  \makeatletter
  \newcommand{\luxmodelfont}{\def\mdseries@sf{sb}\def\bfseries@sf{b}\sffamily}
  \makeatother
\else
  \newfontfamily\luxmodelfont{Inter}[
    Path           = fonts/,
    Extension      = .ttf,
    UprightFont    = Inter-SemiBold,
    BoldFont       = Inter-Bold,
    Scale          = MatchLowercase,
  ]
\fi

\ifdefined\projectname
\tcbuselibrary{listings}
\usetikzlibrary{arrows.meta}
\lstdefinestyle{dlypython}{
  language=Python,
  basicstyle=\ttfamily\footnotesize\color{ink},
  keywordstyle=\bfseries\color{brandblue},
  commentstyle=\color{inkmute},
  stringstyle=\color{codestring},
  showstringspaces=false,
  breaklines=true,
  columns=fullflexible,
  keepspaces=true,
  upquote=true,
  aboveskip=0pt,
  belowskip=0pt,
}
\newtcblisting{pythoncode}[1][]{
  listing only,
  listing style=dlypython,
  enhanced,
  colback=panel,
  colframe=panelborder,
  boxrule=0.6pt,
  borderline west={2pt}{0pt}{brandblue},
  arc=2.5pt,
  left=8pt,
  right=8pt,
  top=5pt,
  bottom=5pt,
  #1
}
\else
\usepackage[letterpaper,left=2.5cm,right=2.5cm]{geometry}
\usepackage{listings}
\lstnewenvironment{pythoncode}{%
  \lstset{
    language=Python,
    basicstyle=\ttfamily\footnotesize,
    showstringspaces=false,
    breaklines=true,
    columns=fullflexible,
    keepspaces=true,
    upquote=true,
  }%
}{}
\fi

\newcommand{\luxsuffix}{2.0}
\newcommand{\lux}{\texttt{luxical~\luxsuffix}\xspace}
\newcommand{\luxold}{\texttt{luxical~1.0}\xspace}
\newcommand{\luxpkg}{\texttt{luxical}\xspace}
\newcommand{\luxtwo}{\texorpdfstring{\textcolor{ink}{{\luxmodelfont Luxical-Two}}}{Luxical-Two}\xspace}
\newcommand{\luxone}{\texorpdfstring{\textcolor{luxonegray}{{\luxmodelfont Luxical-One}}}{Luxical-One}\xspace}
\newcommand{\ghicon}{\raisebox{-0.18em}{\includegraphics[height=1.05em]{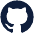}}}
\newcommand{\hficon}{\raisebox{-0.20em}{\includegraphics[height=1.10em]{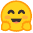}}}
\newcommand{\papershortrun}{Luxical~\luxsuffix\xspace}
\newcommand{\papertitle}{Upgraded Lexical-Dense Embeddings}
\providecommand{\para}[1]{\paragraph*{#1.}}
\ifdefined\projectname
  \projectname{{\fontsize{22.5}{26}\selectfont\textcolor{curatedblue}{Luxical~\luxsuffix}}}
  \projectlogo{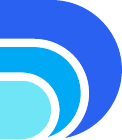}
  \title{\papertitle}
  \teambyline{DatologyAI Team\footnotemark}
  \runningtitle{Luxical~\luxsuffix}
\else
  \title{Luxical~\luxsuffix: \papertitle}
  \author{DatologyAI Team\footnotemark}
  \date{}
\fi

\abstract{%
The release of Luxical~\citep{luxical2025} introduced general-purpose \emph{lexical-dense} text embedding models lightweight enough to run on commodity CPUs. Luxical showed that the flexibility of pretrained embeddings can be paired with the speed of lexical bag-of-ngrams models, and that distillation can transfer the semantic priors from large transformer embedding models to students operating on dramatically different featurizations of text. With \papershortrun we upgrade the Luxical approach along three distinct axes---software, architecture, and training---and release a new open-weights model, \luxtwo, generalized beyond the English-only domain of \luxone. On the \textbf{software} side, the \lux release moves the stack onto a single PyTorch runtime for simpler checkpointing and native GPU support, while faster subword tokenization increases end-to-end CPU throughput by over $60\%$. On the \textbf{architecture} side, we introduce frequency-aware block-sparse n-gram embedding tables that more effectively allocate a fixed parameter budget---assigning wider vectors to frequent n-grams while keeping co-occurring features separated before the dense network---and tune the model's core shape parameters to substantially improve downstream quality. On the \textbf{training} side, we broaden the training data distribution across multilingual prose, source code, and technical text while ensembling four complementary teacher models for a higher-quality distillation signal. All code and model weights---including \lux, \luxtwo, and a fine-tuned programming language identification classifier---are released under the Apache-2.0 license.
\looseness=-1
\par\vspace{0.55em}%
{\color{panelborder}\hrule height 0.4pt}%
\vspace{0.5em}%
\noindent\begin{tabular}{@{}c@{\hspace{0.45em}}l@{\hspace{0.85em}}l@{}}
    \hficon & \textbf{Embedding Model} & \href{https://huggingface.co/DatologyAI/luxical-two}{\texttt{huggingface.co/DatologyAI/luxical-two}} \\[0.2em]
    \hficon & \textbf{Code LangID Classifier} & \href{https://huggingface.co/DatologyAI/luxical-two-code-langid}{\texttt{huggingface.co/DatologyAI/luxical-two-code-langid}} \\[0.2em]
    \ghicon & \textbf{Code} & \href{https://github.com/datologyai/luxical}{\texttt{github.com/datologyai/luxical}}
\end{tabular}%
}

\begin{document}

\maketitle
\footnotetext{See Contributions and Acknowledgments (\cref{sec:contri}) for full author list.}

% ===========================================================================
\section{Introduction}
\label{sec:intro}

Text embedding models act as a Swiss Army knife in modern NLP infrastructure, powering supervised classification, topic routing, clustering, and deduplication from a single vector per document~\citep{reimers2019sentence,muennighoff2023mteb}. Yet despite mature transformer ecosystems and cloud GPUs, large-scale data pipelines still routinely rely on classical bag-of-ngrams classifiers such as \texttt{fastText}~\citep{joulin2017bag} for language identification, domain mining, and web quality filtering~\citep{soldaini2024dolma,shao2024deepseekmath,penedo2024fineweb,li2024dclm,grattafiori2024llama3,wang2025ultrafineweb}. The reason is practical: lexical models are often accurate enough while running faster, cheaper, and more simply on CPUs.

Luxical~\citep{luxical2025} introduced \emph{lexical-dense} embeddings to combine both regimes. A small ReLU network maps sparse TF--IDF subword n-gram features into compact dense vectors, scoring full documents without context-window truncation while distilling semantic structure from transformer teachers. \citet{alephalpha2026kolibri} validated this setup at Common Crawl scale when curating pretraining data for the 78B Kolibri model: four MLP heads trained on frozen \luxone embeddings against \texttt{Qwen3-32B} rubrics reached held-out F1 $0.91$, ahead of \texttt{fastText} ($0.87$) and close to fine-tuned BERT ($0.95$) with no GPU serving.
%Because \luxone was English-only, however, Kolibri still had to fall back to fastText for German.

In this report, we present the next generation of Luxical along three cleanly separated axes---\textbf{software}, \textbf{architecture}, and \textbf{training}---and release an open-weights multi-domain model, \luxtwo\footnote{Throughout this report, we write \lux (and \luxold) in lowercase monospace for the Python software package, and \luxtwo (and \luxone) in sans-serif for the trained open-weights models.}:

\begin{enumerate}
    \item \textbf{Software upgrades (\cref{sec:software_advances}).} \lux moves the sparse-to-dense stack onto native PyTorch with modern checkpointing, unified CPU and accelerator execution, and substantially faster subword tokenization and parallelized vocabulary construction.

    \item \textbf{Architecture upgrades (\cref{sec:architecture_advances}).} We refine the architecture with several changes: introducing a frequency-aware block-sparse vocabulary embedding table and tuning shape parameters to drive higher representation quality at the same or faster serving cost.

    \item \textbf{Training upgrades (\cref{sec:training_advances}).} We broaden pretraining across English prose, over 150 non-English languages, source code, and technical/\allowbreak mathematical text distilled from an ensemble of four complementary teachers, delivering strong zero-GPU performance across supervised classification, low-label judge distillation, and symmetric document matching.
\end{enumerate}

% ===========================================================================
\section{Positioning and Workflows in the Modern Text Ecosystem}
\label{sec:positioning}
\label{sec:workflows}

Across modern text pipelines, practitioners choose between methods that represent a wide spectrum of costs, capabilities, and levels of flexibility. Here we recap four notable paradigms and the distinct relationship that Luxical has to each:

\begin{itemize}
    \item \textbf{Classical lexical classifiers (\texttt{fastText}, \texttt{scikit-\allowbreak learn} TF--IDF linear models).} Bag-of-ngrams classifiers \citep{joulin2017bag,pedregosa2011scikit} remain popular because they are fast and simple to build and run on CPUs. Compared to these methods, Luxical retains CPU-focused bag-of-ngrams practicality while delivering stronger accuracy, reusable embedding vectors, and modular PyTorch-integrated components that can be composed more flexibly into custom architectures (see \cref{sec:software_advances}).

    \item \textbf{Static token embeddings (\texttt{Model2Vec}, Static Sentence Embeddings).} Unigram lookup tables~\citep{tulkens2024model2vec,aarsen2025static} are the closest relatives to Luxical, using distillation to produce fast, reusable token embedding vectors to power high-throughput workloads. Luxical extends the paradigm of static token embeddings with multi-token n-grams, frequency-aware block-sparse vocabulary embeddings (detailed in \cref{sec:architecture_advances}), and a learned nonlinear projection from pooled vocabulary embeddings to output embedding vector.

    \item \textbf{Small transformer encoders (BERT, MiniLM, ModernBERT).} Bidirectional encoders~\citep{devlin2019bert,reimers2019sentence,vujanic2025leaf} are the standard neural approach to text embeddings and fine-tune well into classifiers or regressors. Running them over web-scale corpora, however, requires dealing with their fixed-size context windows and high compute demands (often necessitating GPU-based serving for large workloads). Luxical uses transformer encoders as upstream teachers (detailed in \cref{sec:training_advances}), approaching the downstream quality of small transformers while sidestepping the context-window limits and compute costs of a pure transformer-based approach.

    \item \textbf{LLM judges and decision models.} Multi-billion-parameter GPU decoders (generative LLMs and specialized decision models) serve as strong-yet-expensive zero-shot data annotators. These models leverage scale and test-time reasoning to judge data based on natural language rubrics, often performing well without the use of any pre-annotated training examples. The cost of using these models at scale, however, is often prohibitive. Rather than running decoders over billions of documents, teams instead typically use these models to label $10^3$--$10^5$ examples and then train a fast proxy model to run at full scale. Luxical is built to distill those annotations accurately, via either frozen-embedding classifier heads or end-to-end fine-tuning, and scale efficiently to scoring large corpora (see \cref{tab:cls_main,sec:eval_jev}).
\end{itemize}

In comparison to these complementary paradigms, Luxical trades off some of the sheer speed of highly-optimized lexical classifiers like \texttt{fastText} and unigram tables like \texttt{Model2Vec} for representational richness and multi-task flexibility.
Practitioners like \citet{alephalpha2026kolibri} have found Luxical models capable of delivering higher-quality classification judgments than traditional bag-of-words classifiers on tasks that require subtle semantic decisions, such as assessing the quality of a document for language model pretraining.
We also show in \cref{sec:evaluation} that \luxtwo's embeddings capture semantic structure much closer to that of heavier neural embedders than speed-oriented methods like \texttt{Model2Vec} do.
When applying multiple classifiers to the same body of documents, this shared representation amortizes their cost over a single inference pass, overtaking systems like \texttt{fastText} in aggregate throughput (see \cref{fig:m_head_scaling}).\footnote{Unlike embedding models trained for \emph{asymmetric} query-to-document search, neither \luxone nor \luxtwo was trained for short-query retrieval; while \lux can in principle train search models, we do not recommend using \luxtwo off the shelf for search applications.}

% ===========================================================================
\section{Software, Architecture, and Training Upgrades}
\label{sec:methods}

% ---------------------------------------------------------------------------
\subsection{Background: Lexical-Dense Formulation}
\label{sec:arch_recap}

\para{Lexical TF--IDF features}
Before training, \luxpkg mines a reference corpus for the most frequent contiguous subword n-grams up to a configured maximum length ($5$-grams in \luxone and \luxtwo), saving them as a fixed vocabulary $\mathcal{V}$ alongside their corpus document frequencies. At inference time, a pretrained subword tokenizer converts each document into token IDs; any n-gram span in $\mathcal{V}$ is then counted and normalized into a sparse TF--IDF vector~\citep{sparckjones1972statistical,luxical2025}. Unlike \texttt{fastText}, which uses modulo feature hashing~\citep{joulin2017bag,weinberger2009feature}, this pre-mined vocabulary simply discards unique and ultra-rare n-grams. That trade-off is crucial for longer n-grams: because most $5$-grams appear only once in a corpus, hashing them into a fixed-size table causes heavy collisions that often hurt performance in systems like \texttt{fastText}. By filtering out the long tail upfront, \luxpkg can use higher-order n-grams without hash collisions.

\para{Sparse-to-dense neural projection}
A feed-forward network maps a document's sparse TF--IDF vector $x \in \mathbb{R}^{|\mathcal{V}|}$ onto a $D_{\text{out}}$-dimensional unit-norm dense vector $f(x) \in \mathbb{R}^{D_{\text{out}}}$ in two stages. First, a sparse vocabulary embedding operator $E \in \mathbb{R}^{D_0 \times |\mathcal{V}|}$ sums the TF--IDF-weighted vectors of the active n-grams into a $D_0$-dimensional normalized pooled vector $\hat{z}(x) = E x / \|E x\|_2 \in \mathbb{R}^{D_0}$. Second, a compact ReLU MLP projects $\hat{z}(x)$ to the final unit-norm embedding $f(x)$. This design stays fast on CPU while remaining end-to-end differentiable: the sparse lookup touches only the n-grams present in a document (so per-document gather cost is independent of $|\mathcal{V}|$), and pooling collapses sequence length up front so the dense MLP runs once per document rather than once per token.

\para{Relational distillation}
While one can train this backbone using any differentiable loss, both \luxone and \luxtwo are pretrained to match the in-batch Gram matrix (pairwise cosine similarities) of a teacher encoder. For a batch of $B$ unit-norm document embeddings $U = [u_1, \ldots, u_B]^\top \in \mathbb{R}^{B \times d}$ and temperature $\tau > 0$, we turn each document $i$'s cosine similarities to the other $B - 1$ documents in the batch into a probability distribution via softmax:
\begin{equation}
p_{ij}(U; \tau) = \frac{\exp(\langle u_i, u_j \rangle / \tau)}{\sum_{k \neq i} \exp(\langle u_i, u_k \rangle / \tau)}, \qquad j \neq i.
\label{eq:neighbor_dists}
\end{equation}
Given student embeddings $F \in \mathbb{R}^{B \times D_{\text{out}}}$ and teacher embeddings $T \in \mathbb{R}^{B \times D_T}$, training minimizes the average scaled KL divergence~\citep{hinton2015distilling,luxical2025}:
\begin{equation}
\mathcal{L}_\tau(F, T) = \frac{\tau^2}{B} \sum_{i=1}^{B} \mathrm{KL}\big(p_{i\cdot}(T; \tau) \,\|\, p_{i\cdot}(F; \tau)\big).
\label{eq:distill_loss}
\end{equation}
Because the loss compares only pairwise similarity distributions, the student output dimension $D_{\text{out}}$ is completely decoupled from the teacher's width $D_T$. Up to a constant, this objective has the same gradients as soft cross-entropy and generalizes in-batch InfoNCE~\citep{oord2018representation} from a single positive pair to soft similarity targets (see \cref{app:kl_ce_infonce}).

% ---------------------------------------------------------------------------
\subsection{Software Upgrades}
\label{sec:software_advances}

In \luxold, subword tokenization dominated end-to-end CPU latency, single-threaded vocabulary mining slowed preprocessing, and custom CPU-only Numba~\citep{lam2015numba} sparse matrix-vector routines split inference from training and kept the vocabulary embedding layer off GPUs~\citep{luxical2025}. \lux overhauls all three components purely at the software level:

\para{Faster subword tokenization (\texttt{tokenizers}~1.0)}
In \luxold, \texttt{arrow-\allowbreak tokenize} exported token IDs directly into contiguous Apache Arrow~\citep{apache_arrow} buffers to eliminate Python object-allocation overhead, leaving raw Rust tokenization cost as the bottleneck~\citep{luxical2025}. In \lux, rebuilding \texttt{arrow-\allowbreak tokenize}~2.0 on the v1.0 architecture of Hugging Face \texttt{tokenizers}~\citep{hf_tokenizers} yields a $5.9\times$--$7.9\times$ speedup on WordPiece and a $59\times$--$206\times$ speed\-up ($455\text{M tokens/s}$) on modern byte-level BPE tokenizers (see \cref{app:tokenize_bench}). Removing that $>50\times$ BPE bottleneck eliminates the CPU penalty that previously restricted \luxold models to WordPiece, enabling \luxtwo's multilingual and code-capable tokenizer upgrade (described in \cref{sec:training_advances}).

\para{Parallel sharded Space-Saving vocabulary construction}
\lux parallelizes Space-Saving heavy-hitters n-gram mining~\citep{metwally2005efficient} across lock-free hash shards, speeding up multi-core vocabulary construction by $3.3\times$--$5.4\times$ at the same memory footprint and error bound (details and microbenchmark in \cref{app:space_saving}).

\para{PyTorch-native runtime and \texttt{safetensors} checkpoints}
\lux replaces v1's custom CPU Numba sparse matrix-vector routines and \texttt{.npz} files with PyTorch's native \texttt{EmbeddingBag} operator~\citep{paszke2019pytorch} and \texttt{safetensors} checkpoints (retaining backward compatibility with v1 checkpoints). Training, CPU inference, and the Hugging Face \texttt{transformers} integration now share a single PyTorch module, simplifying ergonomics and enabling accelerator backends such as CUDA for both pretraining and end-to-end classifier fine-tuning (code example given in \cref{fig:api_snippet}).

\begin{figure}[t]
\begin{pythoncode}
import torch, torch.nn as nn
import torch.nn.functional as F
from huggingface_hub import snapshot_download
from luxical import load_model

model = load_model(snapshot_download("DatologyAI/luxical-two"))
dim   = model.dense_projector.output_dim
head  = nn.Sequential(nn.Linear(dim, 384), nn.ReLU(), nn.Linear(384, num_classes))

# 1. Training a classification head on precomputed CPU embeddings (single optimizer step)
embs_np          = model.batch_embed_texts(all_docs)  # batched CPU inference -> NumPy
emb_batch_tensor = torch.from_numpy(embs_np[:batch_size])
head_opt         = torch.optim.AdamW(head.parameters(), lr=1e-3)
loss             = F.cross_entropy(head(emb_batch_tensor), labels[:batch_size])
head_opt.zero_grad(); loss.backward(); head_opt.step()

# 2. End-to-end classifier fine-tuning on GPU (single optimizer step)
model.dense_projector.to("cuda").train()  # CPU featurizer feeds GPU projector
head.to("cuda").train()
ft_opt = torch.optim.AdamW([*model.dense_projector.parameters(), *head.parameters()], lr=1e-4)
embs   = model.embed_texts(batch_docs)    # differentiable tensor on projector's device
loss   = F.cross_entropy(head(embs), batch_labels.to("cuda"))
ft_opt.zero_grad(); loss.backward(); ft_opt.step()
\end{pythoncode}
\caption{Head training on CPU embeddings and end-to-end GPU fine-tuning in \lux.}
\label{fig:api_snippet}
\end{figure}

% ---------------------------------------------------------------------------
\subsection{Architecture Upgrades}
\label{sec:architecture_advances}

\begin{figure}[t]
\centering
\includegraphics[width=\linewidth]{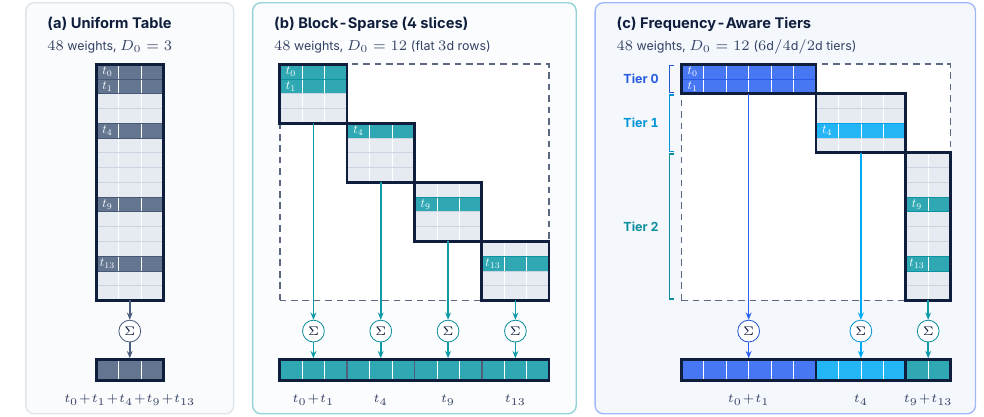}
\caption{Iso-parameter comparison ($|\mathcal{V}|=16$ rows, $48$ weights, five active n-grams) between (a)~a uniform \texttt{nn.EmbeddingBag} ($D_0 = 3$) and the two block-sparse mechanisms in \lux's \texttt{SparseTieredEmbeddingBag}: (b)~equal-width \textbf{block sparsity} (four hash-routed slices, shown contiguously), widening $D_0$ to $12$ at zero extra weights or gather FLOPs, and (c)~\textbf{frequency-aware block sparsity} (three frequency tiers here and eight in \luxtwo), matching $D_0 = 12$ and $48$ weights while concentrating wider vectors on frequent head n-grams.}
\label{fig:tiered_sparse_bag}
\end{figure}

In typical Luxical models, the vocabulary embedding table accounts for over $90\%$ of parameters and checkpoint storage. In \luxone's architecture, a $2\text{M}$-entry table pooled every active n-gram into one $96\text{d}$ vector, applied a ReLU, and passed the result through a $96 \to 3{,}072 \to 3{,}072 \to 192$ ReLU MLP. In \luxtwo, we introduce two \textbf{structural adjustments} and rebalance three \textbf{model-shape parameters} (derivations in \cref{app:theory}; ablations in \cref{sec:eval_ablations,app:capacity_scaling}).

\para{Structural adjustments}
\begin{enumerate}
    \item \textbf{Linear vocabulary pooling.} In \luxold, a ReLU nonlinearity was applied directly to the pooled vocabulary embedding before the MLP; \lux leaves this pooled vector linear, a zero-cost change that consistently improves representation quality (ablation study results given in \cref{tab:ablations}; theoretical discussion in \cref{app:theory}).

    \item \textbf{Frequency-aware block-sparse vocabulary embeddings.} Summing every active n-gram into a single narrow vector as in \luxone (\cref{fig:tiered_sparse_bag}a) leaves two competing problems coupled: widening the pooled vector $D_0$ so co-occurring n-grams collide less before the MLP, and giving frequent head n-grams wider vectors instead of spending most table memory on the rare tail. \lux's \texttt{Sparse\allowbreak Tiered\allowbreak Embedding\allowbreak Bag} separates both mechanisms. \textbf{Block sparsity} routes rows into disjoint output slices at zero extra memory or gather FLOPs (\cref{fig:tiered_sparse_bag}b), while \textbf{frequency-aware width allocation} partitions $\mathcal{V}$ from head to tail into tiers of decreasing vector width whose pooled outputs concatenate into $D_0$ (\cref{fig:tiered_sparse_bag}c). In \cref{tab:ablations}, equal-width block sparsity ($13$ slices) isolates collision relief on its own. \luxtwo partitions $|\mathcal{V}| = 3\text{M}$ across eight unsharded frequency tiers stepping from $480\text{d}$ at the head down to $112\text{d}$ at the tail, reaching $D_0 = 2{,}128$ natively (formal notation and width derivation in \cref{app:theory}).
\end{enumerate}

\para{Tuning model shape}
While all layer dimensions remain configurable in \lux, building our general-\allowbreak purpose \luxtwo model motivated rebalancing three shape parameters relative to \luxone (details in \cref{tab:model_card,sec:eval_ablations}; empirical parameter sweep studies in \cref{app:capacity_scaling}):
\begin{itemize}
    \item \textbf{Increasing vocabulary size to $|\mathcal{V}| = 3\text{M}$.} Whereas $2\text{M}$ n-grams sufficed for English web prose in \luxone, covering multilingual scripts, source code, and technical text warrants a larger lexical budget; we select $|\mathcal{V}| = 3\text{M}$ at the diminishing-returns knee of our vocabulary-scaling sweep given in \cref{app:vocab_scaling}.

    \item \textbf{Narrowing the hidden MLP ($3{,}072 \to 2{,}048$).} Since the dense MLP runs once per document, its compute scales directly with its parameter count. Narrowing both hidden layers from $3{,}072$ to $2{,}048$ offsets the wider $D_0 = 2{,}128$ input layer, cutting dense MLP compute by $12\%$ relative to \luxone with minimal accuracy loss (ablation study in \cref{sec:eval_ablations}).

    \item \textbf{Widening output embeddings ($192\text{d} \to 256\text{d}$).} With the larger vocabulary table, downstream quality keeps improving past $192\text{d}$ before flattening above $256\text{d}$ (sweep experiment in \cref{app:output_dim_scaling}). We therefore widen the output to $256\text{d}$ ($512\text{ B}$/document in FP16).
\end{itemize}

% ---------------------------------------------------------------------------
\subsection{Training Upgrades}
\label{sec:training_advances}

Whereas \luxone was distilled over $50\text{M}$ English FineWeb pages annotated by a single English embedding model (\texttt{Snowflake/\allowbreak snowflake-\allowbreak arctic-\allowbreak embed-\allowbreak m-\allowbreak v2.0}; \citealp{yu2024arctic2}), \luxtwo broadens pretraining to $500\text{M}$ documents ($\approx 2.1\text{ TB}$ of UTF-8 text; \cref{tab:model_card}) spanning English web prose ($30\%$), source code ($30\%$), mathematical and technical text ($25\%$), multilingual web prose across over $150$ non-English languages ($10\%$), and other reference corpora ($5\%$). We pair this broader domain mix with a higher-quality supervision signal, as well, applying \textbf{teacher ensembling}~\citep{zhang2024jasper} across four complementary encoders: \href{https://huggingface.co/google/embeddinggemma-300m}{\texttt{google/\allowbreak embeddinggemma-\allowbreak 300m}}~\citep{vera2025embeddinggemma}, \href{https://huggingface.co/microsoft/harrier-oss-v1-0.6b}{\texttt{microsoft/\allowbreak harrier-\allowbreak oss-\allowbreak v1-\allowbreak 0.6b}}~\citep{microsoft2026harrier}, \href{https://huggingface.co/lightonai/mDenseOn}{\texttt{lightonai/\allowbreak mDenseOn}}~\citep{sourty2026denseon}, and \href{https://huggingface.co/Qwen/Qwen3-Embedding-0.6B}{\texttt{Qwen/\allowbreak Qwen3-\allowbreak Embedding-\allowbreak 0.6B}}~\citep{zhang2025qwen3embedding}. Each teacher's output is $\ell_2$-normalized, scaled by $1/2$, and concatenated into a single target vector so that pairwise target inner products equal the unweighted average of the four teachers' cosine similarities.

Because \luxone's \texttt{bert-\allowbreak base-\allowbreak uncased} WordPiece tokenizer was built specifically for English prose, we switch \luxtwo to the DeepSeek-V4 BPE tokenizer~\citep{deepseek2026v4}. We mine its $3\text{M}$ $1$--$5$-gram vocabulary from a $50\text{M}$-document stratified sample that upweights multilingual text and source code to $30\%$ each to improve coverage of non-English scripts and code idioms. Finally, with $10\times$ more documents available than in \luxone, we train in a single pass at batch size $B = 8{,}192$ rather than repeating three epochs. \Cref{tab:model_card} summarizes \luxtwo alongside \luxone, and we provide additional training details in \cref{app:init_dynamics}.

\begin{table}[t]
\centering
\footnotesize
\setlength{\tabcolsep}{6.0pt}
\caption{Model card comparing \luxone against \luxtwo (see \cref{app:layer0_two_jobs} for exact per-tier widths in \luxtwo's frequency-aware vocabulary table).}
\label{tab:model_card}
\begin{tabular}{@{}lll@{}}
\toprule
\textbf{Property} & \textbf{\luxone} & \textbf{\luxtwo} \\
\midrule
Hugging Face ID & \href{https://huggingface.co/DatologyAI/luxical-one}{\texttt{DatologyAI/luxical-one}} & \href{https://huggingface.co/DatologyAI/luxical-two}{\texttt{DatologyAI/luxical-two}} \\
Tokenizer & \texttt{bert-base-uncased} (WordPiece) & \texttt{DeepSeek-V4} (BPE) \\
Vocabulary $|\mathcal{V}|$ & $2.0\text{M}$ ($1$--$5$-grams) & $3.0\text{M}$ ($1$--$5$-grams) \\
Vocab.\ embedding & Uniform $96\text{d}$ (with ReLU) & Frequency-aware ($8$ tiers, $D_0 = 2{,}128$, linear) \\
Output dimension $D_{\text{out}}$ & $192\text{d}$ & $256\text{d}$ \\
Parameters (emb.\ / non-emb.\ / total) & $192.0\text{M}$ / $10.3\text{M}$ / $202.3\text{M}$ & $485.0\text{M}$ / $9.1\text{M}$ / $494.1\text{M}$ \\
\midrule
Training data coverage & English web prose & English, multilingual prose, code, \& technical text \\
Training documents & $50\text{M}$ ($3$ epochs) & $500\text{M}$ ($1$ epoch) \\
Distillation teachers & $1$ encoder & $4$-encoder ensemble \\
Distillation temperature $\tau$ & $3.0$ & $0.05$ \\
\midrule
License & Apache-2.0 & Apache-2.0 \\
\bottomrule
\end{tabular}
\end{table}
\FloatBarrier
\needspace{7\baselineskip}

% ===========================================================================
\section{Empirical Evaluation}
\label{sec:evaluation}

\subsection{Throughput}
\label{sec:eval_speed}

\begin{figure}[!htb]
    \centering
    \includegraphics[width=\linewidth]{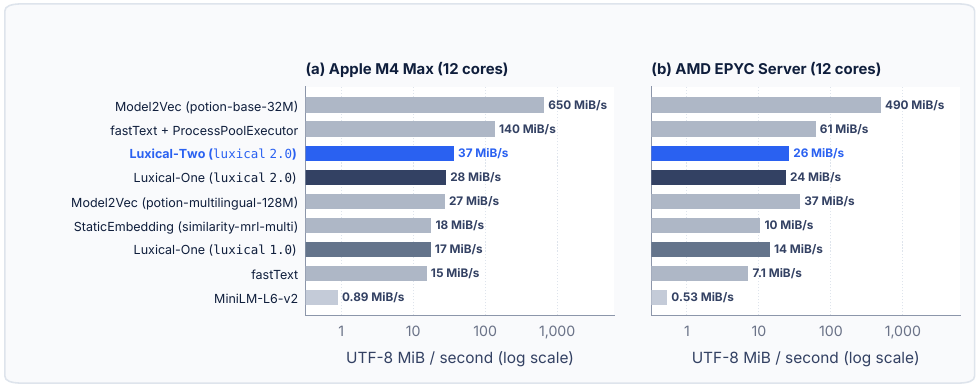}
    \caption{End-to-end CPU \emph{document-embedding} throughput ($\text{UTF-8 MiB/s}$, log scale) from raw strings to \texttt{float32} vectors across 12 physical cores on (a)~Apple M4~Max and (b)~an AMD EPYC server (additional details in \cref{app:single_core_scaling}).}
    \label{fig:throughput_100k}
    \end{figure}

\begin{figure}[!htb]
    \centering
    \includegraphics[width=\linewidth]{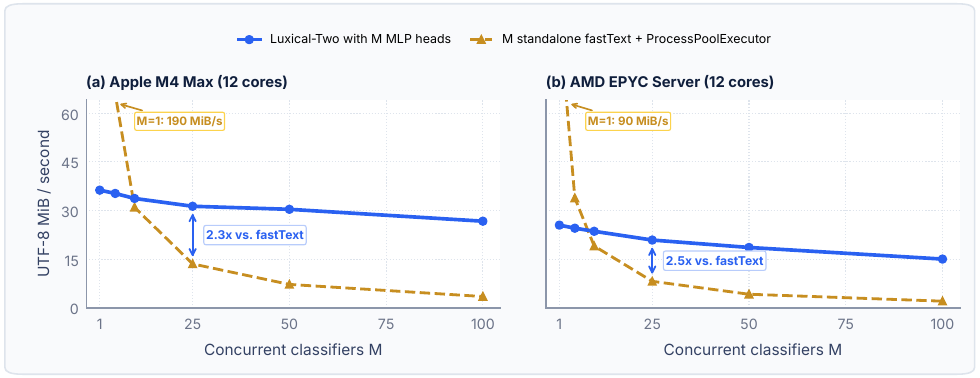}
    \caption{End-to-end CPU \emph{classification} throughput ($\text{UTF-8 MiB/s}$) across $M \in \{1, 5, 10, 25, 50, 100\}$ concurrent classifiers per document on 12 cores (standalone \texttt{fastText} is off-scale at $190$ and $90\text{ MiB/s}$ at $M = 1$; \cref{app:single_core_scaling}).}
    \label{fig:m_head_scaling}
    \end{figure}

A key motivation for lexical-dense models is running scoring and organization workloads over massive text corpora without incurring the financial or complexity costs of GPUs. We therefore begin our empirical evaluations by asking how fast \lux runs on commodity CPUs---both when generating general-purpose document embeddings (\cref{fig:throughput_100k}) and when performing classification with varying numbers of concurrent classifiers in parallel (\cref{fig:m_head_scaling}). We study two different machines each with 12 physical CPU cores: an Apple M4~Max workstation and an AMD EPYC cloud server. On these machines, \luxtwo embeds full FineWeb documents at $37\text{ MiB/s}$ and $26\text{ MiB/s}$ of UTF-8 text (benchmark details in \cref{app:software_benchmarks}). This implies that a single 12-core EPYC node can process roughly $100\text{ GB}$ of raw text per hour, which in turn suggests that a modest 20-node CPU cluster could embed all $44\text{ TB}$ of uncompressed FineWeb~\citep{penedo2024fineweb} in under 24 hours.

These speeds represent a substantial performance improvement shipped in \lux, which runs embedding on identical \luxone weights $1.6\text{--}1.7\times$ faster across both CPUs when compared to \luxold (\cref{fig:throughput_100k}). Additionally, the careful design of \luxtwo enables it to run slightly faster than \luxone despite its overall increase in model parameters ($494\text{M}$ vs.\ $202\text{M}$). 

Compared with other throughput-optimized embedding systems, \luxtwo runs over $40\times$ faster than \texttt{MiniLM-L6-v2}, outpaces SentenceTransformers \texttt{StaticEmbedding}~\citep{aarsen2025static} and single-process \texttt{fastText}, and beats \texttt{Model2Vec} (\texttt{potion-\allowbreak multilingual-\allowbreak 128M})~\citep{tulkens2024model2vec} on M4~Max despite carrying nearly $4\times$ as many parameters ($494\text{M}$ vs.\ $128\text{M}$). On the EPYC system, \luxtwo stays within $1.4\text{--}2.3\times$ of \texttt{potion-\allowbreak multilingual-\allowbreak 128M} and 12-worker \texttt{fastText} while delivering significantly stronger quality on downstream evaluations (shown in \cref{sec:eval_classification,sec:eval_similarity}). The tiny English-only \texttt{potion-\allowbreak base-\allowbreak 32M} illustrates an altogether different tradeoff between raw speed and model expressiveness, providing an interesting point of reference (one whose speed may not be fully realizable in many practical settings due to the constraints of network bandwidth).

\para{Multi-task classification throughput}
When curation pipelines evaluate multiple classifiers on every document, sharing a single dense feature representation across text classifiers fundamentally changes the tradeoff between running more classification judgments and achieving higher throughput (\cref{fig:m_head_scaling}). While 12-worker \texttt{fastText} is faster at executing a single classification task, the end-to-end nature of \texttt{fastText} necessitates repeating featurization and scoring $M$ times when running $M$ classification tasks. In contrast, computing one $256\text{d}$ \luxtwo embedding vector per document and evaluating $M$ lightweight MLP classification heads that use this as their feature vector keeps throughput nearly flat as the number of classification tasks increases. This means that with \luxpkg, extending from the four-classifier scale of Kolibri~\citep{alephalpha2026kolibri} to more extensive multi-property annotation schemas like \texttt{propella-1}~\citep{idahl2026propella} is possible at a nearly negligible increase in cost. Additionally, because the embedding step accounts for over $99\%$ of single-classifier compute, this speedup holds even when classifiers are developed sequentially over time. For instance, caching \texttt{int8}-quantized $256\text{d}$ vectors for all $\sim 15\text{B}$ FineWeb documents would require under $4\text{ TB}$---over $10\times$ smaller than the $44\text{ TB}$ raw text---and would allow researchers to deploy MLP quality classifiers developed after the time of bulk embedding to re-score the entire corpus in mere minutes on the same 20-node cluster.

% ---------------------------------------------------------------------------
\subsection{Downstream Classification Quality}
\label{sec:eval_classification}

High throughput only matters if the resulting embeddings hold up on downstream tasks. Since multi-classifier scoring on shared embeddings is a primary use-case for \luxpkg, we assembled an 8-task benchmark suite spanning public binary, multiclass, and multilabel datasets (details in \cref{app:cls_metadata}), and refer to the mean across these 8 tasks as the \textbf{classification score}. \Cref{tab:cls_main} tabulates the results of training a lightweight 2-layer ReLU MLP classification head on top of frozen precomputed embeddings across \luxtwo, \luxone, and \texttt{Model2Vec}~\citep{tulkens2024model2vec,minish2026classifiers}. We compare these embedding systems against two lexical classification baselines trained independently on each task: a \texttt{scikit-\allowbreak learn} TF--IDF-featurized linear model~\citep{pedregosa2011scikit} and a \texttt{fastText} classifier. We also compare against two transformer embedding models (\texttt{Embedding\allowbreak Gemma-\allowbreak 300M} and \texttt{Qwen3-\allowbreak Embedding-\allowbreak 0.6B}) in order to quantify how much the distilled \luxtwo captures from its teachers.\footnote{Additional SentenceTransformers \texttt{StaticEmbedding}~\citep{aarsen2025static} baselines and end-to-end fine-tuning comparisons appear in \cref{app:static_cls,app:ft_cls}.}

\begin{table}[!htb]
\centering
\scriptsize
\setlength{\tabcolsep}{2.4pt}
\caption{Test scores across 8 public classification and multilabel benchmarks, comparing per-task end-to-end lexical classifiers against frozen-embedding MLP heads on static models and two GPU transformer teachers (\texttt{EmbeddingGemma-300M} and \texttt{Qwen3-Embedding-0.6B}). Binary ranking uses $\text{Gini} = 2\,\mathrm{AUC} - 1 \in [0, 1]$ to match the scale of F1 in \textbf{Classification Score} (protocols, \texttt{StaticEmbedding}, and end-to-end fine-tuning results in \cref{app:cls_metadata,app:static_cls,app:ft_cls}). Best per row is \textbf{bold}; second best is \underline{underlined}.}
\label{tab:cls_main}
\resizebox{\linewidth}{!}{%
\begin{tabular}{@{}llcccccccc@{}}
\toprule
& & \multicolumn{2}{c}{\textbf{End-to-End Lexical}} & \multicolumn{4}{c}{\textbf{Frozen Static}} & \multicolumn{2}{c}{\textbf{Frozen Teachers}} \\
\cmidrule(lr){3-4} \cmidrule(lr){5-8} \cmidrule(lr){9-10}
\multirow{2}{*}{\textbf{Task} \textnormal{(\#\,cls, multi-label)}} & \multirow{2}{*}{\textbf{Metric}} & \multirow{2}{*}{\textbf{\texttt{sklearn}}} & \multirow{2}{*}{\textbf{\texttt{fastText}}} & \multicolumn{2}{c}{\textbf{\texttt{potion}}} & \multirow{2}{*}{\textbf{\luxone}} & \multirow{2}{*}{\textbf{\luxtwo}} & \multirow{2}{*}{\textbf{\texttt{EmbGemma}}} & \multirow{2}{*}{\textbf{\texttt{Qwen3}}} \\
\cmidrule(lr){5-6}
& & & & \makebox[2.8em]{\textbf{\texttt{32M}}} & \makebox[2.8em]{\textbf{\texttt{128M}}} & & & & \\
\midrule
Binarized FineWeb-Edu (2, No) & Gini $\uparrow$ & 0.867 & 0.867 & 0.877 & 0.871 & 0.899 & 0.910 & \textbf{0.920} & \underline{0.913} \\
Amazon Products (9, No) & Macro-F1 $\uparrow$ & 0.704 & \textbf{0.748} & 0.700 & 0.663 & 0.673 & 0.689 & \underline{0.718} & 0.683 \\
arXiv Subject (40, No) & Macro-F1 $\uparrow$ & 0.754 & 0.740 & 0.714 & 0.663 & 0.642 & 0.729 & \underline{0.756} & \textbf{0.764} \\
Language ID (10, No) & Macro-F1 $\uparrow$ & 0.982 & 0.954 & \underline{0.989} & 0.975 & 0.974 & 0.988 & \textbf{0.996} & 0.986 \\
Prog.\ Language ID (10, No) & Macro-F1 $\uparrow$ & 0.967 & \textbf{0.977} & 0.943 & 0.919 & 0.897 & \underline{0.974} & 0.964 & \underline{0.974} \\
Book Genres (16, Yes) & Micro-F1 $\uparrow$ & 0.633 & 0.641 & 0.664 & 0.653 & 0.664 & 0.671 & \textbf{0.700} & \underline{0.680} \\
GoEmotions (18, Yes) & Micro-F1 $\uparrow$ & 0.530 & 0.516 & \underline{0.533} & 0.499 & 0.429 & 0.486 & \textbf{0.564} & 0.525 \\
StackOverflow Tags (100, Yes) & Micro-F1 $\uparrow$ & 0.654 & 0.646 & 0.655 & 0.610 & 0.634 & 0.696 & \textbf{0.729} & \underline{0.723} \\
\midrule
\textbf{Classification Score} & \textbf{Mean} $\uparrow$ & 0.761 & 0.761 & 0.759 & 0.732 & 0.727 & 0.768 & \textbf{0.793} & \underline{0.781} \\
\bottomrule
\end{tabular}}
\end{table}

Reading \cref{tab:cls_main} column-wise shows the breadth and strength of \luxtwo. Among frozen static embeddings, \luxtwo ($0.768$ classification score) leads clearly across the board---beating \luxone ($0.727$) on all 8 tasks, outperforming both frozen \texttt{Model2Vec} checkpoints ($0.759$ / $0.732$), and surpassing both per-task \texttt{scikit-\allowbreak learn} ($0.761$) and 8 separate \texttt{fastText} models ($0.761$) from a single shared embedding pass. \luxtwo lands within $1.3\text{ pp}$ of \texttt{Qwen3-Embedding-0.6B} ($0.781$), too, showing how multi-teacher distillation can help a much cheaper model compete against a 600M-parameter transformer.

Looking at the table row by row gives us a more nuanced picture of where \luxtwo is gaining its advantages and where more old-school lexical classification pipelines still hold an edge. On clean keyword-rich benchmarks such as arXiv Subject ($0.754$ for \texttt{scikit-learn}), Programming Language ID ($0.977$ for \texttt{fastText}), and Amazon Products ($0.748$ for \texttt{fastText}, ahead of both transformer teachers), end-to-end lexical classifiers fitted directly to task-specific n-grams still match or edge past frozen embeddings---though end-to-end fine-tuning closes nearly that entire gap for \luxtwo ($0.747$, $0.979$, and $0.736$, respectively; \cref{app:ft_cls}).

On harder semantic curation and multilabel tasks, however, the picture flips even without fine-tuning. On Binarized FineWeb-Edu, \luxone ($0.899$) already beats every lexical and \texttt{Model2Vec} baseline, and \luxtwo pushes Gini to $0.910$ (just $0.3\text{ pp}$ behind \texttt{Qwen3-Embedding-0.6B}) while also leading all CPU baselines on Book Genres ($0.671$). \luxtwo similarly scores $+4.1\text{ pp}$ ahead of the next CPU baseline on 100-label StackOverflow Tags ($0.696$), a task which remains far from saturated given the even higher scores attained by both transformer models ($0.729$ and $0.723$ for \texttt{EmbeddingGemma-300M} and \texttt{Qwen3-Embedding-0.6B}, respectively).
% ---------------------------------------------------------------------------
\subsection{Low-Label Sample Efficiency}
\label{sec:eval_jev}

\begin{figure}[!htb]
\centering
\includegraphics[width=\linewidth]{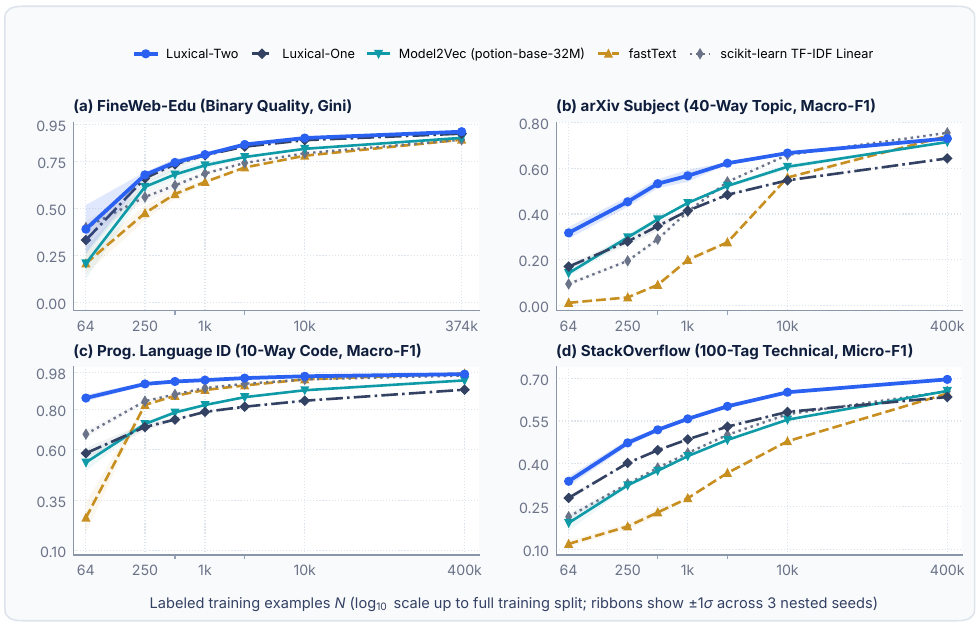}
\caption{Test performance across training budgets $N \in \{64, 250, 500, 1\text{k}, 2.5\text{k}, 10\text{k}\}$ and the full training split ($374\text{k}$--$400\text{k}$ examples; $\log_{10}$ scale, mean $\pm 1\sigma$ over 3 nested seeds), comparing frozen-embedding MLP classifiers against standalone lexical classifiers (full 12-model frozen and end-to-end fine-tuned results across 6 tasks in \cref{app:sample_efficiency}).}
\label{fig:sample_efficiency}
\end{figure}

We additionally study how representation priors affect classification performance as we vary the quantity of training data available. In \cref{fig:sample_efficiency} we sweep training example budgets from $N = 64$ to $10{,}000$ alongside the full training split ($374\text{k}$--$400\text{k}$ examples) on four illustrative tasks. Every model uses held-out validation splits for early stopping and multilabel F1 decision-threshold tuning (details in \cref{app:sample_efficiency}), so although more extensive per-$N$ hyperparameter sweeps might be expected to provide some boost to the performance of from-scratch baselines at small $N$, these curves reflect well-regularized standard recipes across all methods.

Comparing the four subplots in \cref{fig:sample_efficiency} reveals two distinct regimes for \luxtwo: \textbf{transient head starts} and \textbf{persistent advantages}. While \luxtwo demonstrates impressive sample efficiency in the $N \leq 10{,}000$ low-data regime across all tasks, as $N$ scales up to the full training split, the four tasks diverge. Clear-cut tasks where keyword clues shine (arXiv Subject and Programming Language ID) show a trend of from-scratch lexical models eventually catching up at full dataset scale ($400\text{k}$ examples). On more semantically nuanced tasks (Binarized FineWeb-Edu and 100-label StackOverflow Tags), the gap never closes: \luxtwo at $N = 10{,}000$ already surpasses full-dataset ($374\text{k}$ and $400\text{k}$) \texttt{fastText}, and \luxtwo continues to improve steadily with more data. From the results of this study, we hypothesize that distillation-based pretraining provides a head start across all tasks, but that it is \luxtwo's richer n-gram featurization and nonlinear projection that are critical for providing the extra signal that keeps paying off into high-data regimes when nuanced distinctions matter.

% ---------------------------------------------------------------------------
\subsection{Paired Document Matching}
\label{sec:eval_similarity}

To investigate the symmetric full-document similarity geometry of \luxtwo (a property which matters for workloads such as clustering and semantic deduplication~\citep{abbas2023semdedup}), we use a \textbf{paired document matching} task~\citep{luxical2025}. In each of 23 corpora spanning \textbf{English} web and scientific text, \textbf{Multilingual} FineWeb2 ($9$ non-English scripts), and CodeParrot \textbf{Source Code} ($10$ programming languages), we bisect $25{,}000$ documents into $50{,}000$ halves, and for each half we rank the remaining $49{,}999$ document-halves by cosine similarity, grading the frequency at which we recover the sibling document-half in the top 10 positions (\cref{tab:split_retrieval_summary}; per-corpus results are given in \cref{app:per_task_split}). We compare \luxone and \luxtwo against English and multilingual \texttt{Model2Vec} and \texttt{StaticEmbedding} models, two of the transformer-based embedding models used as teachers for \luxtwo, and a brute-force untrained lexical baseline that applies the hashing trick and IDF weighting to lowercased $3$--$5$-character substrings across $8{,}192$ buckets (this gives a baseline for how much matching is possible purely from surface string and identifier overlap).

\begin{table}[!htb]
\centering
\footnotesize
\setlength{\tabcolsep}{6.0pt}
\caption{Paired document matching Recall@10 across English ($4$ corpora: FineWeb, FinePDFs, Wikipedia, peS2o), Multilingual FineWeb2 ($9$ languages), and CodeParrot ($10$ languages), plus their equal-weight \textbf{Domain Mean} (per-corpus scores in \cref{app:per_task_split}). Best is \textbf{bold}; second best is \underline{underlined}.}
\label{tab:split_retrieval_summary}
\begin{tabular}{@{}lcccc@{}}
\toprule
\textbf{Model} & \textbf{English} & \textbf{Multilingual} & \textbf{Code} & \textbf{Domain Mean} \\
\midrule
Hashed Char $3$--$5$-gram ($8{,}192\text{d}$) & 0.568 & 0.464 & 0.424 & 0.485 \\
\texttt{Model2Vec} (\texttt{potion-base-32M}, EN, $512\text{d}$) & 0.664 & 0.196 & 0.494 & 0.451 \\
\texttt{Model2Vec} (\texttt{potion-multilingual-128M}, $256\text{d}$) & 0.586 & 0.534 & 0.462 & 0.528 \\
\texttt{StaticEmbedding} (\texttt{retrieval-mrl-en}, $1{,}024\text{d}$) & 0.746 & 0.234 & 0.536 & 0.505 \\
\texttt{StaticEmbedding} (\texttt{similarity-mrl-multi}, $1{,}024\text{d}$) & 0.601 & 0.546 & 0.437 & 0.528 \\
\luxone ($192\text{d}$) & 0.727 & 0.296 & 0.438 & 0.487 \\
\midrule
\textbf{\luxtwo} ($256\text{d}$) & 0.797 & 0.711 & 0.687 & 0.731 \\
\midrule
\texttt{EmbeddingGemma-300M} ($768\text{d}$) & \textbf{0.900} & \textbf{0.854} & \underline{0.779} & \textbf{0.844} \\
\texttt{Qwen3-Embedding-0.6B} ($1{,}024\text{d}$) & \underline{0.859} & \underline{0.768} & \textbf{0.896} & \underline{0.841} \\
\bottomrule
\end{tabular}
\end{table}

The untrained $8{,}192\text{d}$ character hashing baseline reveals the narrow specialization of every static unigram baseline covered by \cref{tab:split_retrieval_summary}, as each performs near or below baseline in at least one domain (\luxone, similarly, performs well below baseline on multilingual data and near-baseline on code data due to a similar narrow focus on English data). \luxtwo, on the other hand, clears the lexical floor by wide margins in every domain simultaneously, though still falling substantially behind the ceiling embodied by the Qwen and Gemma embedding models.

% ---------------------------------------------------------------------------
\subsection{Ablation Studies: From \luxone to \luxtwo}
\label{sec:eval_ablations}

To isolate the impact of the architectural and training changes in \cref{sec:architecture_advances,sec:training_advances}, we step one modification at a time from the released \luxone to \luxtwo, running a full $500\text{M}$-document training run at each step. By tracking online distillation KL divergence loss alongside classification score and paired document matching Recall@10, we provide several complementary measurements of model quality.

\begin{figure}[!htb]
\centering
\includegraphics[width=\linewidth]{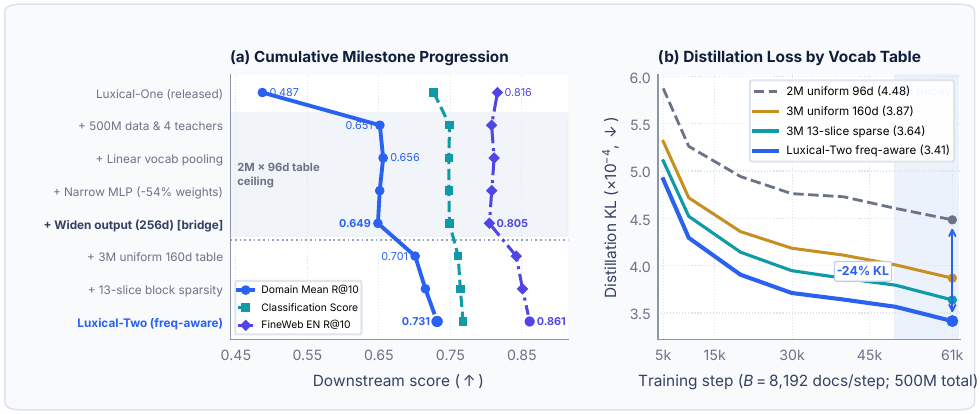}
\caption{Full-scale ($500\text{M}$-document) interpolation from \luxone to \luxtwo: (a)~downstream progression across all eight milestones in \cref{tab:ablations}, and (b)~online distillation KL divergence loss trajectories ($\times 10^{-4}$, lower is better) across the four vocabulary-table designs.}
\label{fig:kl_trajectories}
\end{figure}

\begin{table}[!htb]
\centering
\footnotesize
\setlength{\tabcolsep}{3.2pt}
\caption{Metrics across the eight cumulative milestones in \cref{fig:kl_trajectories}a. Rows above the rule keep \luxone's $2\text{M}$-entry table fixed up to a shared \emph{bridge} model; rows below expand and structure the $3\text{M}$-entry table up to \luxtwo. Best per column is \textbf{bold}; second best is \underline{underlined}.}
\label{tab:ablations}
\begin{tabular}{@{}lccccccccc@{}}
\toprule
& & & & & & \multicolumn{4}{c}{\textbf{Document Matching R@10}} \\
\cmidrule(lr){7-10}
\textbf{Cumulative Configuration} & $\boldsymbol{D_0}$ & \textbf{GB} & \textbf{MLP} & \textbf{KL}$_{\times 10^{-4}}$ & \shortstack{\textbf{Classification}\\\textbf{Score}} & \textbf{EN} & \textbf{Multi} & \textbf{Code} & \textbf{Mean} \\
\midrule
\luxone (released, $50\text{M}$ EN, $\tau\!=\!3.0$) & 96 & 0.89 & 10.32M & --- & 0.727 & 0.727 & 0.296 & 0.438 & 0.487 \\
$+$ $500\text{M}$ data, BPE, 4 teachers ($\tau\!=\!0.05$) & 96 & 0.88 & 10.32M & 4.63 & 0.749 & 0.731 & 0.638 & 0.585 & 0.651 \\
$+$ Linear vocabulary pooling & 96 & 0.88 & 10.32M & 4.57 & 0.748 & 0.734 & 0.642 & 0.592 & 0.656 \\
$+$ Narrow MLP ($3{,}072 \to 2{,}048$) & 96 & 0.86 & 4.78M & 4.71 & 0.748 & 0.730 & 0.638 & 0.585 & 0.651 \\
$+$ Widen output ($192\text{d} \to 256\text{d}$) \emph{[bridge]} & 96 & 0.86 & 4.92M & 4.48 & 0.749 & 0.726 & 0.636 & 0.584 & 0.649 \\
\midrule
$+$ $3\text{M}$ uniform $160\text{d}$ table & 160 & 2.05 & 5.05M & 3.87 & 0.761 & 0.772 & 0.688 & 0.642 & 0.701 \\
$+$ 13-slice block sparsity ($13 \times 160\text{d}$) & 2,080 & 2.06 & 8.98M & \underline{3.64} & \underline{0.764} & \underline{0.785} & \underline{0.701} & \underline{0.660} & \underline{0.715} \\
\textbf{\luxtwo (freq.-aware, 8 tiers)} & 2,128 & 2.08 & 9.08M & \textbf{3.41} & \textbf{0.768} & \textbf{0.797} & \textbf{0.711} & \textbf{0.687} & \textbf{0.731} \\
\bottomrule
\end{tabular}
\end{table}

\textbf{Training recipe and backbone efficiency (upper half of \cref{tab:ablations}).} Upgrading to the $500\text{M}$-document multi-domain corpus, BPE n-grams, and four-teacher ensemble drives the expected surge in Multilingual and Code matching while holding English steady. More subtly, the three architectural tweaks that follow---linear pooling, narrowing the MLP, and widening the output---roughly cancel out in net downstream score. Linear pooling absorbs the small quality dip from halving the dense MLP parameters, leaving a much leaner \emph{bridge} backbone with lower distillation KL divergence loss before we scale the vocabulary table.

% In the upper half of \cref{tab:ablations}, moving from \luxone's English-only setup to our $500\text{M}$-document multi-domain corpus, BPE n-grams, and four-teacher ensemble drives a large jump on Multilingual and Code while keeping English steady. Beyond that training upgrade, the remaining adjustments on top of \luxone's $96\text{d}$ vocabulary table nearly offset each other in net downstream score. Removing the post-pooling ReLU gives a small free gain, narrowing the MLP from $3{,}072$ to $2{,}048$ trades that gain back to halve dense MLP parameters, and widening the output from $192\text{d}$ to $256\text{d}$ lowers distillation KL without lifting downstream scores.

\textbf{Table capacity and structure (lower half of \cref{tab:ablations}).} Once the training recipe is fixed, model quality is bottlenecked by the vocabulary table. Simply expanding to a uniform $3\text{M} \times 160\text{d}$ table delivers the largest single jump across every metric. Crucially, however, \emph{how} those weights are organized matters nearly as much as how many there are: at virtually unchanged table memory ($\approx2\text{ GB}$), introducing 13-slice block sparsity and frequency-aware tiers yields another substantial gain across all domains, with frequency-aware allocation helping most on source code.

% In the lower half of \cref{tab:ablations}, starting from the shared bridge checkpoint, expanding and structuring the vocabulary table improves both distillation KL and every downstream metric. Expanding to a uniform $3\text{M} \times 160\text{d}$ table gives the largest single jump across classification and document matching. Routing those same weights across $13$ block-sparse slices reduces within-document collisions at unchanged table memory and lifts scores further. Finally, making block widths frequency-aware across eight tiers in \luxtwo focuses capacity on frequent head phrases, yielding another gain across all domains and especially on source code matching.

\textbf{Capacity-dependent output scaling.} Although widening $D_{\text{out}}$ from $192\text{d}$ to $256\text{d}$ lowers KL divergence loss without lifting downstream scores on the smaller bridge model, a companion output-width sweep on \luxtwo (detailed in \cref{app:output_dim_scaling}) shows consistent downstream gains all the way to $512\text{d}$. Output dimensionality appears to pay off only once the upstream vocabulary table is rich enough to saturate it.

% One notable additional remark is that despite widening $D_{\text{out}}$ from $192\text{d}$ to $256\text{d}$ not driving an increase in downstream performance for the \luxone architecture adjustments, in a companion output-width sweep of \luxtwo (\cref{app:output_dim_scaling}) we see that at the larger model scale there actually is a clear pattern of downstream gains at larger output dimension that persist all the way to $512\text{d}$.

\FloatBarrier

% ===========================================================================
\section{Case Study: Programming Language Identification}
\label{sec:case_study}
To illustrate how \luxtwo performs when adapted end-to-end to a specialized production task, we conduct a case study on \textbf{programming language identification}: determining the language of a source code file or snippet from its raw text alone.

While file extensions often provide a convenient signal in clean software repositories, relying on metadata alone breaks down across many real-world workflows. Large-scale web corpora, developer forums, technical documentation, and chat logs routinely contain unlabeled code blocks or snippets stripped of filenames altogether~\citep{li2023starcoder,lozhkov2024starcoder2}. Even within version-controlled repositories, extensions are frequently missing (e.g., extensionless scripts), ambiguous (such as \texttt{.h} shared across C, C++, and Objective-C, or \texttt{.m} across MATLAB and Objective-C), or mislabeled~\citep{fratantonio2024magika}. Accurate content-based programming language identification is therefore a foundational primitive for code-corpus curation.

Complementing the 10-way \texttt{codeparrot/github-code} embedding benchmark in \cref{tab:cls_main}, we fine-tune \luxtwo end-to-end on a sample of Stack v3 for programming language identification (released at \href{https://huggingface.co/DatologyAI/luxical-two-code-langid}{\texttt{DatologyAI/\allowbreak luxical-\allowbreak two-\allowbreak code-\allowbreak langid}}) and benchmark it against widely used, best-in-class detectors spanning the full spectrum of model families and serving costs: rule-based and Bayesian heuristics (\texttt{GitHub Linguist}, \texttt{go-enry}, \texttt{Highlight.js}, \texttt{hyperpolyglot}), dedicated lightweight neural and ML detectors (\texttt{Magika}, \texttt{Betlang}, \texttt{PLangRec}, \texttt{Guesslang}, \texttt{VS Code language detection}, \texttt{codelang-detect}), and fine-tuned transformer encoders (\texttt{DeepSCC-RoBERTa}, \texttt{PECAN CodeBERT}, \texttt{philomath-1209}). To test both in-domain accuracy and cross-domain generalization, we evaluate all systems on two benchmarks: a held-out \textbf{in-distribution} split of Stack v3 ($11{,}000$ documents) and the \textbf{out-of-distribution} Rosetta Code benchmark ($7{,}912$ documents), measuring macro-F1 across the 11 languages supported in common by all baselines.\footnote{We restrict this comparison to the 11-language intersection because many off-the-shelf code detectors support only a fixed, narrow set of languages.}

\begin{table}[!htb]
\centering
\footnotesize
\setlength{\tabcolsep}{6.0pt}
\caption{Programming language identification performance across Stack v3 ($11{,}000$ documents) and Rosetta Code ($7{,}912$ documents), reporting macro-F1 and accuracy on the 11 common languages (C, C\#, C++, Java, JavaScript, PHP, Python, R, Ruby, Scala, Swift). Best non-test-set-contaminated score per column is \textbf{bold}; second best is \underline{underlined} ($^{*}$trained on test examples, i.e. contaminated).}
\label{tab:language_classification}
\begin{tabular}{@{}lcccc@{}}
\toprule
& \multicolumn{2}{c}{\textbf{Stack v3}} & \multicolumn{2}{c}{\textbf{Rosetta Code (OOD)}} \\
\cmidrule(lr){2-3} \cmidrule(lr){4-5}
\textbf{Model or Detector} & \textbf{F1} & \textbf{Acc} & \textbf{F1} & \textbf{Acc} \\
\midrule
\texttt{Magika 1.0.3}~\citep{fratantonio2024magika}               & 0.9474 & 0.9134 & 0.9048 & 0.8674 \\
\texttt{Magika 2.0.0rc0}~\citep{fratantonio2024magika}            & 0.9191 & 0.8746 & 0.9047 & 0.8673 \\
\texttt{Betlang}~\citep{almloff2026betlang}                    & 0.9470 & 0.9312 & 0.9270 & 0.9061 \\
\texttt{philomath-1209}~\citep{singh2023philomath}             & 0.9288 & 0.9167 & 0.9888\rlap{$^{*}$} & 0.9866\rlap{$^{*}$} \\
\texttt{PLangRec}~\citep{rodriguezprieto2025plangrec}                   & 0.9278 & 0.9063 & 0.9355 & \underline{0.9149} \\
\texttt{DeepSCC-RoBERTa}~\citep{yang2021deepscc}            & 0.9159 & 0.9010 & \textbf{0.9605} & \textbf{0.9577} \\
\texttt{PECAN CodeBERT}~\citep{feng2020codebert}             & 0.9099 & 0.8676 & 0.9028 & 0.8289 \\
\texttt{VS Code language detection}~\citep{vscode_langdetect} & 0.9034 & 0.8535 & 0.8984 & 0.8587 \\
\texttt{Guesslang}~\citep{somda2021guesslang}                  & 0.9005 & 0.8535 & 0.8880 & 0.8458 \\
\texttt{codelang-detect}~\citep{ozer2025codelangdetect}            & 0.8268 & 0.7866 & 0.7976 & 0.7677 \\
\texttt{GitHub Linguist}~\citep{github_linguist}            & 0.7990 & 0.7089 & 0.8424 & 0.7730 \\
\texttt{go-enry}~\citep{go_enry}                    & 0.6730 & 0.5705 & 0.5947 & 0.5316 \\
\texttt{Highlight.js}~\citep{highlightjs}               & 0.5412 & 0.4544 & 0.4695 & 0.3899 \\
\texttt{hyperpolyglot}~\citep{hyperpolyglot}              & 0.5149 & 0.4573 & 0.4983 & 0.4712 \\
\midrule
\textbf{\luxtwo{} (frozen)}         & \underline{0.9697} & \underline{0.9493} & 0.9093 & 0.8587 \\
\textbf{\luxtwo{} (end-to-end)}     & \textbf{0.9822} & \textbf{0.9712} & \underline{0.9363} & 0.8994 \\
\bottomrule
\end{tabular}
\end{table}

As shown in \cref{tab:language_classification}, \luxtwo consistently outperforms or matches specialized baselines. On the in-distribution Stack v3 test set, \luxtwo achieves $0.9822$ macro-F1, clearing the strongest baseline (\texttt{Magika 1.0.3} at $0.9474$) by $+3.48\text{ pp}$ and outperforming transformer-based detectors such as \texttt{DeepSCC-RoBERTa} ($0.9159$) and \texttt{PECAN CodeBERT} ($0.9099$) by over $6.6\text{ pp}$. More importantly, this performance holds up under distribution shift: on the out-of-distribution Rosetta Code benchmark, \luxtwo achieves $0.9363$ macro-F1---ranking second overall among non-contaminated baselines, trailing only the fine-tuned \texttt{DeepSCC-RoBERTa} transformer ($0.9605$) while outperforming \texttt{Magika}, \texttt{Betlang}, \texttt{PLangRec}, \texttt{PECAN CodeBERT}, and every heuristic detector. Although programming language identification is just one application, these results highlight the strength of \luxtwo as a general-purpose foundation: a single CPU-friendly lexical-dense backbone can be fine-tuned end-to-end to rival or surpass purpose-built neural classifiers and GPU transformers without sacrificing throughput.

% ===========================================================================
\section{Conclusion}
\label{sec:conclusion}

\papershortrun shows that lexical-dense CPU models still have plenty of room to improve in speed, generality, and quality. The \lux software release delivers smoother PyTorch-centric ergonomics, higher throughput no longer bottlenecked by tokenization, and a frequency-aware block-sparse vocabulary table architecture. \luxtwo validates these advances and combines them with multi-teacher distillation over a much broader distribution of documents. Together, \luxtwo offers teams a fast, general-purpose default for CPU-based text organization workloads, and \lux makes it straightforward for practitioners to train domain-specific lexical-dense embedding models of their own.

% ===========================================================================
\section{Contributions and Acknowledgments}
\label{sec:contri}

\begin{tabularx}{\textwidth}{@{}>{\bfseries}p{0.2\textwidth}X@{}}
Core \mbox{Contributors} &
Luke Merrick, Troy Dutton, and Anshuman Suri \\
\noalign{\vspace{0.75em}}

% Leadership &
% TBD \\
% \noalign{\vspace{0.75em}}

Acknowledgments &
Josh Wills and Jack Urbanek \\
\end{tabularx}

\bibliographystyle{abbrvnat}
\clearpage
\bibliography{references}

\ifdefined\beginappendix
  \beginappendix
\else
  \appendix
\fi

% ===========================================================================
% Appendix A: Vocabulary Design, Initialization, and Distillation Objective
% ===========================================================================
\section{Vocabulary Design, Initialization, and Distillation Objective}
\label{app:theory}

% ---------------------------------------------------------------------------
\subsection{Vocabulary Embedding Trade-Offs and Tier Schedule}
\label{app:layer0_two_jobs}

Because vocabulary pooling is linear (prior to $\ell_2$ normalization), we can view the vocabulary layer as a compressed linear sketch~\citep{charikar2004finding,weinberger2009feature} of a document's sparse n-gram bag. In this view, we have a representational bottleneck that creates two distinct failure modes in the setting of a fixed parameter budget:
\begin{enumerate}
    \item \textbf{Pooling collisions (governed by pooled width $D_0$):} A typical document activates several hundred n-grams at once. By standard random-projection intuition~\citep{johnson1984extensions}, if we want to keep co-occurring features approximately orthogonal, then the necessary pooled dimension $D_0$ scales with the number of \emph{active n-grams per document}. When every active n-gram adds its representation into one narrow vector ($D_0 = d = 96$ in \luxone), hundreds of features collide inside $\mathbb{R}^{96}$ before the MLP ever sees them (and applying ReLU directly to that pooled vector, as we did in \luxold, further discards half the signed sketch, leading to the empirical performance gap measured by the ablation study of \cref{sec:eval_ablations}). \lux's new design reduces collisions by routing n-grams into $s$ disjoint output slices, widening the pooled sketch to $D_0 = s \cdot d$ at zero extra table memory or lookup FLOPs.

    \item \textbf{Per-n-gram capacity (governed by vector width $d$):} Widening $D_0$ by slicing a uniform table into many narrow blocks helps with collisions but does not address a second important limit: the capacity provided by a finite-size vector. Every n-gram assigned to a width-$d$ slice has only $d$ parameters and can influence the first hidden layer only through a $d$-dimensional input subspace of the model's first MLP layer. We know that frequent head n-grams tend to be far more polysemous, appearing across many natural languages, programming languages, and domains, whereas rare tail n-grams usually mark narrow, specific phrases. Effective representation of these frequent and important n-grams may therefore require a certain bandwidth, and using a too-small vector width $d$ for these may bottleneck the Luxical modeling process into only being able to learn a less effective representation. If we give all n-grams the same vector width and also expand our featurization to a long tail of infrequently-occurring n-grams, an overall fixed parameter budget will cause us to potentially bottleneck the per-n-gram vector size unfavorably.
\end{enumerate}

Frequency-aware tiering resolves both tensions at once: partitioning $\mathcal{V}$ from head to tail into separate tiers gives the more important high-frequency n-grams high-dimensional vectors (higher capacity), and concatenating the tiers' pooled outputs naturally produces a wide, low-collision $D_0$ without needing extra intra-tier slicing.\footnote{\lux's \texttt{SparseTieredEmbeddingBag} supports optional intra-tier slicing via a single \texttt{nn.EmbeddingBag} index-offset trick (whereas unequal-width tiers use one \texttt{EmbeddingBag} per tier), though intra-tier slicing is not used in \luxtwo.} Specifically, \luxtwo partitions $|\mathcal{V}| = 3\text{M}$ into eight unsharded tiers (\texttt{32k:480, 32k:400, 64k:320, 128k:272, 256k:224, 512k:176, 1024k:144, 952k:112}), yielding pooled width $D_0 = 2{,}128$ (\cref{app:zipf_tiering} explains how these tier sizes and widths are chosen).

% ---------------------------------------------------------------------------
\subsection{Vocabulary Tier Sizing Based on a Zipfian N-Gram Frequency Heuristic}
\label{app:zipf_tiering}

\begin{table}[!htb]
    \centering
    \footnotesize
    \setlength{\tabcolsep}{4.5pt}
    \caption{Empirical n-gram distribution across doubling frequency octaves ($4\text{M}$-entry $1$--$5$-gram vocabulary over $46{,}000$ held-out documents). Squared TF--IDF weight is each octave's share of $\sum x_i^2$ across $\ell_2$-normalized document vectors; the final column divides that share by each octave's share of vocabulary rows ($1.0\times$ is uniform).}
    \label{tab:zipf_octaves}
    \begin{tabular}{@{}lcccc@{}}
    \toprule
    \textbf{Frequency Octave (Rank $r$)} & \textbf{Share of Rows} & \textbf{N-Gram Occurrences} & \textbf{Squared TF--IDF Weight} & \textbf{Weight / Row} \\
    \midrule
    Top $0$ -- $256\text{k}$ (Head) & $6.4\%$ & $\mathbf{64.3\%}$ & $\mathbf{69.1\%}$ & $\mathbf{10.80\times}$ \\
    $256\text{k}$ -- $512\text{k}$ & $6.4\%$ & $9.4\%$ & $7.9\%$ & $1.23\times$ \\
    $512\text{k}$ -- $1.0\text{M}$ & $12.2\%$ & $9.2\%$ & $7.9\%$ & $0.64\times$ \\
    $1.0\text{M}$ -- $2.0\text{M}$ & $25.0\%$ & $9.4\%$ & $8.2\%$ & $0.33\times$ \\
    $2.0\text{M}$ -- $4.0\text{M}$ (Tail) & $50.0\%$ & $7.8\%$ & $6.9\%$ & $\mathbf{0.14\times}$ \\
    \bottomrule
    \end{tabular}
\end{table}

N-gram frequencies in prose and code follow a steep Zipfian distribution~\citep{zipf1949human}. To give a concrete example of this distribution, we computed empirical n-gram frequency statistics for a $4\text{M}$-entry vocabulary consisting of $1$--$5$-grams (over tokens from the \texttt{DeepSeek-V4} tokenizer). We used $2{,}000$ documents from each of the 23 corpora of our paired-document matching benchmark (which covered various English sources, multilingual FineWeb2 data, and CodeParrot code data) for a total of $46{,}000$ documents. These empirical results, which are shown in \cref{tab:zipf_octaves}, demonstrate two striking patterns:
\begin{enumerate}
    \item \textbf{Extreme head-to-tail skew in signal per row:} The top $256\text{k}$ n-grams make up just $6.4\%$ of the table, yet they account for $64.3\%$ of all document n-gram occurrences and $69.1\%$ of total squared TF--IDF weight. By contrast, the rarest half of the vocabulary ($2\text{M}$--$4\text{M}$) takes up $50\%$ of the rows while contributing only $6.9\%$ of that weight---over a $75\times$ gap in weight per row ($10.80\times$ vs.\ $0.14\times$).

    \item \textbf{Roughly constant occurrences per doubling octave:} Under a Zipfian distribution, occurrence probability falls roughly as $1/r$. As a result, doubling a rank interval $[R, 2R)$ doubles the number of vocabulary rows while roughly halving the average occurrence rate per row. The two effects largely cancel out: every doubling octave above the head contributes a nearly constant share of active n-grams per document ($\sim 8$--$9\%$ in \cref{tab:zipf_octaves}).
\end{enumerate}

\para{Tier boundaries}
Guided by these two patterns, we partition the frequency-sorted vocabulary into a $32\text{k}$ head tier followed by doubling octaves ($32\text{k}, 64\text{k}, 128\text{k}, 256\text{k}, 512\text{k}, 1{,}024\text{k}, \ldots$), trimming the final tier to match the target vocabulary size $|\mathcal{V}|$ ($952\text{k}$ when $|\mathcal{V}| = 3\text{M}$). Because the tiers are ordered most-frequent first, this layout is \emph{prefix-nested}: scaling to smaller or larger vocabularies (evaluated in \cref{app:vocab_scaling}) simply drops or appends tail octaves without changing the width or collision behavior of any head tier.

\para{Per-tier vector widths}
One natural baseline for assigning a vector width $d_t$ to each tier would be to halve it every octave so that every octave uses the same amount of memory (similar to adaptive input representations in language modeling; \citealp{baevski2019adaptive}). In both theory and practice, however, halving $d_t$ per octave is too aggressive, because the two bottlenecks from \cref{app:layer0_two_jobs} both exhibit concave returns to vector width. Regarding per-n-gram capacity, extra dimensions on even the most important n-grams bring diminishing returns past a few hundred coordinates, whereas shrinking rare tail n-gram embeddings down too aggressively may push them below the bandwidth needed for an effective semantic representation. Regarding pooling collisions, each of the octave-spaced frequency tiers contributes a roughly equal number of active n-grams per document, so compressing its pooled slice of the vocabulary embedding output to a too-small size exacerbates within-slice collision issues. In \luxtwo we therefore instead shrink $d_t$ sublinearly by roughly $0.8\times$ per doubling octave (rounded to multiples of $16$): $480 \to 400 \to 320 \to 272 \to 224 \to 176 \to 144 \to 112$. This schedule lets per-octave memory grow modestly ($\sim 1.6\times$ per octave rather than $2\times$), allowing us to allocate large vectors to the most frequent, important, and likely-polysemous n-grams while keeping every tier in the tail of the frequency distribution above $100\text{d}$ (summing naturally to $D_0 = 2{,}128$).

% ---------------------------------------------------------------------------
\subsection{Initialization Dynamics and Full-Scale Training Recipe}
\label{app:init_dynamics}

Initializing a tiered vocabulary table raises two subtle issues when training with AdamW:
\begin{enumerate}
    \item \textbf{Balancing norms across unequal-width tiers:} PyTorch's default \texttt{nn.EmbeddingBag} initialization draws every coordinate from $\mathcal{N}(0, 1)$, which gives a width-$d_t$ vector an expected $\ell_2$ norm of $\sqrt{d_t}$. Left uncorrected, a $480\text{d}$ head n-gram starts out more than twice as long as a $112\text{d}$ tail n-gram, skewing the concatenated pooled vector $z(x)$ before $\ell_2$ normalization. Instead, we initialize every tier so that all n-grams share the same expected $\ell_2$ norm $c$ (specifically, uniform on $[-c\sqrt{3/d_t}, +c\sqrt{3/d_t}]$ so $\mathbb{E}[\|e_i\|_2^2] = c^2$). That way, each n-gram's initial contribution to $z(x)$ reflects only its TF--IDF weight, regardless of which tier it lives in.

    \item \textbf{Choosing the initial norm scale $c$ under AdamW:} Because the pooled vector is $\ell_2$-normalized ($\hat z(x) = z(x) / \|z(x)\|_2$), multiplying every embedding vector by a positive constant $c$ leaves the forward pass completely unchanged. Under AdamW, however, $c$ directly controls how fast embeddings move. AdamW normalizes each coordinate's gradient by its running root-mean-square, so an active coordinate changes by roughly the learning rate $\eta$ per update regardless of gradient scale. On a $d_t$-dimensional vector of norm $c$, taking a step of size $\sim \eta$ in each coordinate moves the vector by $\|\Delta e_i\|_2 \approx \eta \sqrt{d_t}$, producing a relative (angular) update of roughly $\eta \sqrt{d_t} / c$. If we start at unit norm ($c = 1.0$) with $\eta = 10^{-3}$, a rare n-gram that appears only a handful of times during a single-epoch pass rotates by just a few hundredths of a radian per update and barely leaves its random initialization. Instead we initialize to a much smaller $c = 0.02$, which makes each AdamW step large relative to the initial vector (while still remaining safely above floating-point underflow). This ensures the representations of even rare n-grams move meaningfully on their first few appearances.
\end{enumerate}

\Cref{tab:init_ablation} shows the impact of this single constant on a $10\text{M}$-document ($1{,}221$-step) run of the \luxtwo architecture: switching from $c = 1.00$ to $c = 0.02$ lowers distillation KL divergence loss by $23\%$ and lifts paired document matching Recall@10 by $+10.2\text{ pp}$.

\begin{table}[!htb]
\centering
\footnotesize
\setlength{\tabcolsep}{6.0pt}
\caption{Initialization-norm ablation on a $10\text{M}$-document ($1{,}221$-step) run of the \luxtwo architecture.}
\label{tab:init_ablation}
\begin{tabular}{@{}lccc@{}}
\toprule
\textbf{Initialization Scale ($10\text{M}$ docs)} & \textbf{KL}$_{\times 10^{-4}}$ & \textbf{Classification Score} & \textbf{Matching R@10} \\
\midrule
Unit-norm initialization ($c = 1.00$) & 7.50 & 0.726 & 0.495 \\
\textbf{Small equal-norm initialization ($c = 0.02$, default)} & \textbf{5.75} & \textbf{0.750} & \textbf{0.597} \\
\bottomrule
\end{tabular}
\end{table}

\para{Full-scale training hyperparameters}
For our $500\text{M}$-document runs, we train for one pass ($61{,}035$ steps) at batch size $B = 8{,}192$ and distillation temperature $\tau = 0.05$. We use AdamW with $\beta_1 = \beta_2 = 0.9$, peak learning rate $10^{-3}$, and a warmup--stable--decay schedule ($5\%$ linear warmup, $75\%$ constant plateau, $20\%$ linear decay).

% ---------------------------------------------------------------------------
\subsection{Relational KL Divergence as Generalized In-Batch InfoNCE}
\label{app:kl_ce_infonce}

The relational KL objective in \cref{eq:distill_loss} can also be viewed as a soft-target generalization of contrastive InfoNCE~\citep{oord2018representation}. For each document $i$ in a batch, the KL divergence between the teacher and student neighbor distributions equals their cross-entropy minus the teacher's own entropy. Expanding the cross-entropy using the softmax definition in \cref{eq:neighbor_dists} gives
\begin{align}
\underbracket[0.5pt]{\mathrm{KL}\big(p_{i\cdot}(T; \tau) \,\|\, p_{i\cdot}(F; \tau)\big)}_{\text{teacher--student KL divergence}}
&= \underbracket[0.5pt]{H\big(p_{i\cdot}(T; \tau),\, p_{i\cdot}(F; \tau)\big)}_{\text{teacher--student cross-entropy}}
   \;-\; \underbracket[0.5pt]{H\big(p_{i\cdot}(T; \tau)\big)}_{\text{teacher entropy}}, \nonumber \\[6pt]
\text{where}\quad \underbracket[0.5pt]{H\big(p_{i\cdot}(T; \tau),\, p_{i\cdot}(F; \tau)\big)}_{\text{teacher--student cross-entropy}}
&= -\sum_{j \neq i} p_{ij}(T; \tau)\, \log p_{ij}(F; \tau) \nonumber \\[4pt]
&= \underbracket[0.5pt]{-\frac{1}{\tau} \sum_{j \neq i} p_{ij}(T; \tau)\, \langle f_i, f_j \rangle}_{\text{teacher-weighted attraction}}
   \;+\; \underbracket[0.5pt]{\log \sum_{k \neq i} \exp\!\big(\langle f_i, f_k \rangle / \tau\big)}_{\text{in-batch repulsion}}.
\label{eq:ce_infonce}
\end{align}
Because the teacher entropy $H\big(p_{i\cdot}(T; \tau)\big)$ does not depend on the student embeddings $F$, minimizing the KL objective has the exact same gradients as minimizing this cross-entropy (up to the $\tau^2$ scaling factor of \citealp{hinton2015distilling}).

When the teacher distribution places all of its probability mass on a single positive peer $j$, the teacher entropy vanishes and both the KL divergence and cross-entropy in \cref{eq:ce_infonce} collapse identically to standard in-batch InfoNCE:
\begin{equation}
\begin{aligned}
\underbracket[0.5pt]{\mathrm{KL}\big(p_{i\cdot}(T; \tau) \,\|\, p_{i\cdot}(F; \tau)\big)}_{\text{teacher--student KL divergence}}
&= \underbracket[0.5pt]{H\big(p_{i\cdot}(T; \tau),\, p_{i\cdot}(F; \tau)\big)}_{\text{teacher--student cross-entropy}}
   \;-\; \underbracket[0.5pt]{\;\vphantom{\big(}0\;}_{\mathclap{\substack{\text{teacher}\\\text{entropy}}}} \\[8pt]
&= -\frac{1}{\tau}\langle f_i, f_j \rangle \;+\; \log \sum_{k \neq i} \exp\!\big(\langle f_i, f_k \rangle / \tau\big) \\[4pt]
&= \underbracket[0.5pt]{-\log \frac{\exp\!\big(\langle f_i, f_j \rangle / \tau\big)}{\sum_{k \neq i} \exp\!\big(\langle f_i, f_k \rangle / \tau\big)}}_{\text{standard in-batch InfoNCE}}.
\end{aligned}
\label{eq:infonce_limit}
\end{equation}

In practice, we compute and track KL loss rather than cross-entropy loss for two reasons: subtracting the teacher entropy yields a zero-floored loss ($0$ when student and teacher match exactly) that is more directly comparable across batch sizes and temperatures (as reported in \cref{sec:eval_ablations}), and passing log-probabilities directly into PyTorch's \texttt{F.kl\_div} is convenient, performant, and numerically stable.

\clearpage

% ===========================================================================
% Appendix B: Empirical Capacity Scaling
% ===========================================================================
\section{Empirical Capacity Scaling: Vocabulary Size and Output Dimensionality}
\label{app:capacity_scaling}

% ---------------------------------------------------------------------------
\subsection{Scaling N-Gram Vocabulary Size via Progressively Introducing New Vocabulary Tiers}
\label{app:vocab_scaling}

\begin{figure}[!htb]
\centering
\includegraphics[width=\linewidth]{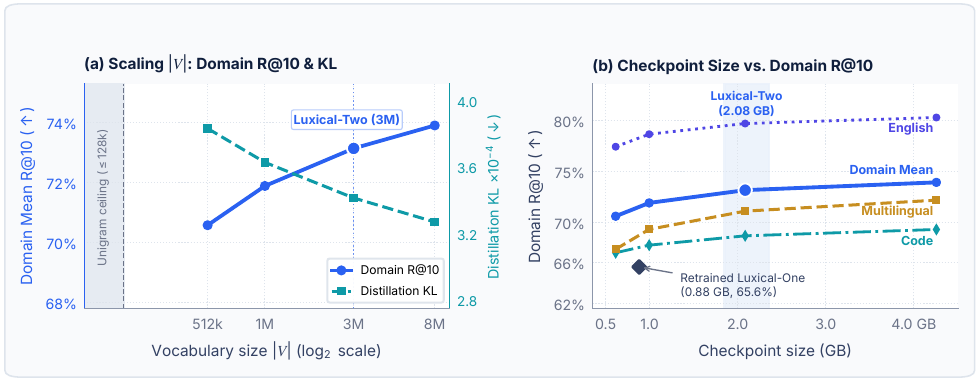}
\caption{Progressive tiered vocabulary-size scaling. (a)~Domain Mean Recall@10 and distillation KL divergence loss improve steadily as $|\mathcal{V}|$ grows. (b)~Plotted against checkpoint size, multilingual scripts benefit most from expanding the vocabulary up to \luxtwo ($3\text{M}$ entries), while even the smallest $512\text{k}$ tiered model outperforms the retrained \luxone architecture at a smaller memory footprint.}
\label{fig:vocab_tier_sweep}
\end{figure}

Unlike unigram static tables (\texttt{Model2Vec}, \citealp{tulkens2024model2vec}; \texttt{StaticEmbedding}, \citealp{aarsen2025static}), whose vocabularies are capped by a $\sim 30\text{k}$--$128\text{k}$ subword tokenizer, indexing $1$--$5$-grams lets \lux scale lexical capacity by over an order of magnitude while keeping per-document CPU lookup proportional to document length rather than $|\mathcal{V}|$. Holding the $(2{,}048, 2{,}048)$ MLP and $256\text{d}$ output fixed, we sweep $|\mathcal{V}|$ across $512\text{k}$ (5 tiers, $0.61\text{ GB}$), $1.024\text{M}$ (6 tiers, $0.99\text{ GB}$), $3.00\text{M}$ (8 tiers, $2.08\text{ GB}$, \luxtwo), and $8.00\text{M}$ entries (9 tiers, $4.26\text{ GB}$) at full training scale ($500\text{M}$ training documents) (\cref{fig:vocab_tier_sweep}).

Increasing the vocabulary embedding table via increasingly narrow vectors assigned to rare tail octaves ($144 \to 112 \to 96$ in each added vocabulary tier as motivated in \cref{app:zipf_tiering}) lowers distillation KL divergence loss ($3.83 \to 3.27 \times 10^{-4}$) and improves both Recall@10 ($0.706 \to 0.739$ across domains) and classification score ($0.763 \to 0.770$) as vocabulary size is scaled up ($512\text{k} \to 8\text{M}$). Expanding the long tail of the n-gram vocabulary primarily benefits non-English scripts such as Hindi and Arabic and has a lower impact on ASCII-heavy code evaluations ($+2.3\text{ pp}$).

% ---------------------------------------------------------------------------
\subsection{Scaling Output Width and Training-Horizon Effects}
\label{app:output_dim_scaling}

\begin{figure}[!htb]
\centering
\includegraphics[width=\linewidth]{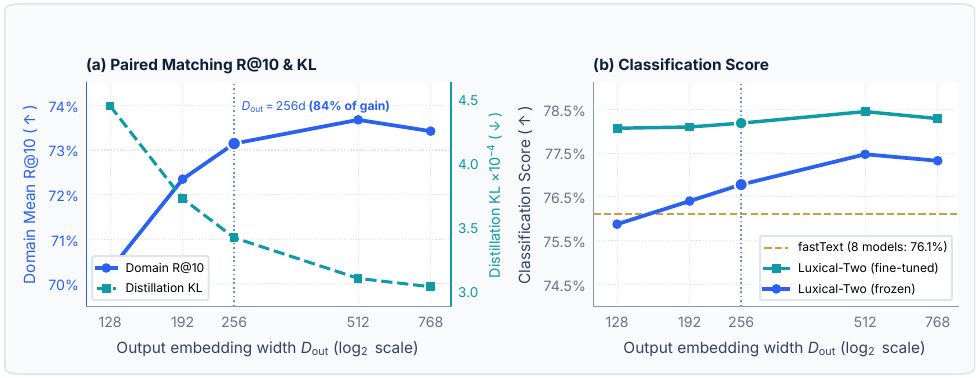}
\caption{Output-dimension sweep on the \luxtwo backbone across $D_{\text{out}} \in \{128, 192, 256, 512, 768\}$. (a)~Domain Mean Recall@10 climbs steeply to $256\text{d}$ and peaks at $512\text{d}$ before dipping slightly, even as distillation KL divergence loss continues to fall. (b)~Frozen classification score follows the same $512\text{d}$ peak, whereas end-to-end fine-tuning remains nearly flat down to $128\text{d}$.}
\label{fig:output_dim_knee}
\end{figure}

Holding \luxtwo's 8-tier vocabulary table ($|\mathcal{V}| = 3\text{M}$, $D_0 = 2{,}128$) and $(2{,}048, 2{,}048)$ MLP fixed at $500\text{M}$ documents, we sweep output width across $D_{\text{out}} \in \{128, 192, 256, 512, 768\}$ (\cref{fig:output_dim_knee}). Distillation KL divergence loss falls monotonically through $768\text{d}$ ($4.44 \to 3.03 \times 10^{-4}$), whereas Recall@10 and classification score climb steeply to $256\text{d}$, peak at $512\text{d}$, and dip slightly at $768\text{d}$. By contrast, end-to-end fine-tuned classification score stays nearly flat from $128\text{d}$ through $512\text{d}$. Note that training horizon matters when sweeping $D_{\text{out}}$: in shorter $30\text{M}$-document runs ($3{,}662$ steps), wide projections appeared under-trained, and evaluation scores peaked at $256\text{d}$, whereas in $500\text{M}$-document training runs the peak eval score was observed at $512\text{d}$ output dimension.

\clearpage

% ===========================================================================
% Appendix C: Software Pipeline and Runtime Microbenchmarks
% ===========================================================================
\section{Software Pipeline and Runtime Microbenchmarks}
\label{app:software_benchmarks}

% ---------------------------------------------------------------------------
\subsection{Subword Tokenization Microbenchmark}
\label{app:tokenize_bench}

\Cref{tab:arrow_tokenize_bench} benchmarks isolated subword tokenization on $100{,}000$ FineWeb documents ($294.9\text{ MiB}$ UTF-8) on an Apple M4~Max. Rebuilding \texttt{arrow-\allowbreak tokenize}~2.0.0 on \texttt{tokenizers}~1.0~\citep{hf_tokenizers} speeds up WordPiece (\luxone) by $7.89\times$ and DeepSeek-V4 BPE (\luxtwo) by $206\times$ ($455\text{M tokens/s}$), turning BPE tokenization into a negligible fraction of total embedding latency.

\begin{table}[ht]
\centering
\small
\caption{Tokenization throughput on $100{,}000$ FineWeb documents ($294.9\text{ MiB}$ UTF-8) on an Apple M4~Max, comparing \texttt{arrow-tokenize}~1.0.2 (\texttt{tokenizers}~0.21) against \texttt{arrow-tokenize}~2.0.0 (\texttt{tokenizers}~1.0).}
\label{tab:arrow_tokenize_bench}
\begin{tabular}{@{}llrrrrr@{}}
\toprule
\textbf{Tokenizer} & \textbf{Threads} & \textbf{v1.0.2 Time} & \textbf{v1.0.2 Speed} & \textbf{v2.0.0 Time} & \textbf{v2.0.0 Speed} & \textbf{Speedup} \\
\midrule
BERT WordPiece & 1 thread & 47.70 s & 1.42M tok/s & 8.05 s & 8.40M tok/s & \textbf{5.93$\times$} \\
BERT WordPiece & Default pool & 5.46 s & 12.4M tok/s & 0.692 s & 97.7M tok/s & \textbf{7.89$\times$} \\
\midrule
DeepSeek-V4 BPE & 1 thread & 64.30 s & 1.05M tok/s & 1.08 s & 62.2M tok/s & \textbf{59.3$\times$} \\
DeepSeek-V4 BPE & Default pool & 30.60 s & 2.21M tok/s & 0.148 s & 455M tok/s & \textbf{206$\times$} \\
\bottomrule
\end{tabular}
\end{table}

% ---------------------------------------------------------------------------
\subsection{Parallel Sharded Space-Saving Vocabulary Construction}
\label{app:space_saving}

Unlike lexical systems that rely on the hashing trick, all \luxpkg models use a fixed-at-initialization vocabulary of n-grams. Therefore, before training a \lux model, we mine the training corpus for the top-$|\mathcal{V}|$ subword n-grams and their approximate frequencies in a single streaming pass using the Space-Saving heavy-hitters algorithm~\citep{metwally2005efficient}. Over a stream of $M$ n-gram occurrences and a table of $C$ slots (typically $C \ge 2|\mathcal{V}|$), Space-Saving increments an existing count when one is available for the encountered n-gram and otherwise replaces the minimum-count item with the current one. This simple trick guarantees that every tracked count overestimates its true count by at most $M/C$. In \luxold, maintaining one global minimum-count table serialized vocabulary mining onto a single CPU core.

\para{Lock-free hash-space sharding}
To parallelize Space-Saving with zero locks, atomics, or inter-thread merging, \lux partitions the 64-bit n-gram hash space across $P$ worker threads using upper hash bits independent of slot indexing:
\begin{equation}
\mathrm{shard}(h) \;=\; \big(h \gg 40\big) \bmod P.
\label{eq:space_saving_shard}
\end{equation}
Each worker owns a disjoint table of $C/P$ slots (keeping total memory constant at $C$), traverses shared batches of $\sim 2^{20}$ tokens in parallel, and updates only keys with $\mathrm{shard}(h) = p$. Under a well-mixed 64-bit hash, each shard processes $\approx M/P$ occurrences in $C/P$ slots, preserving the overestimation bound $(M/P)/(C/P) = M/C$ in expectation. At the end of the pass, the $P$ strictly disjoint tables concatenate with no key deduplication, sort by count, and truncate to $|\mathcal{V}|$.

On $50{,}000$ BPE-tokenized FineWeb documents ($C = 30\text{M}$ slots), sharding cuts wall time from $52.7\text{ s}$ ($P = 1$) to $16.1\text{ s}$ ($P = 4$, $3.3\times$) and $9.8\text{ s}$ ($P = 8$, $5.4\times$), and achieves a $3.4\times$ speedup at $P = 4$ across a full multi-million-document FineWeb shard ($\sim 6.0\text{ min}$).

% ---------------------------------------------------------------------------
\subsection{Per-Stage CPU Inference Latency Breakdown}
\label{app:stage_latency}

\begin{figure}[!htb]
\centering
\includegraphics[width=\linewidth]{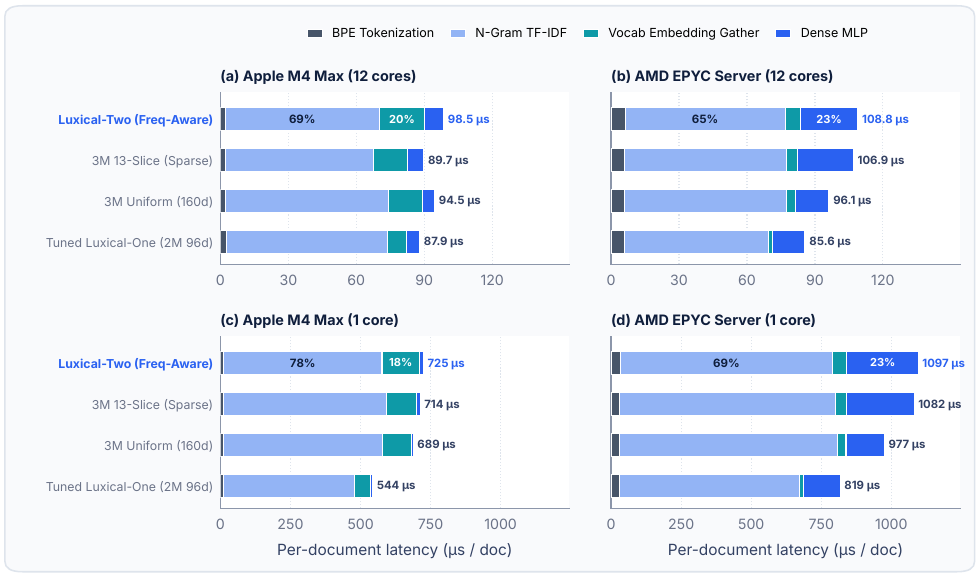}
\caption{Per-document CPU stage latency ($\mu\text{s/doc}$) across the four vocabulary-table designs in \cref{tab:ablations} on $100{,}000$ FineWeb documents ($294.9\text{ MiB}$ UTF-8, batch size $4{,}096$) at \textbf{12 physical cores} (top: (a)~Apple M4~Max, (b)~AMD EPYC~9654) and \textbf{1 physical core} (bottom: (c)~Apple M4~Max, (d)~AMD EPYC~9654).}
\label{fig:stage_latency}
\end{figure}

\Cref{fig:stage_latency} decomposes per-document CPU latency across the four vocabulary-table designs in \cref{tab:ablations} at 12 cores and 1 core on Apple M4~Max and AMD EPYC~9654. Across all four panels, \texttt{tokenizers}~1.0 BPE tokenization takes just $2$--$6\%$ of wall time while Numba $1$--$5$-gram TF--IDF featurization accounts for $65$--$78\%$ of \luxtwo. The two remaining stages split differently across the two CPUs: on M4~Max, the $2{,}048$-unit MLP accounts for only $2$--$8\%$ of wall time while \texttt{SparseTieredEmbeddingBag} lookup takes $19$--$20\%$; on EPYC, the reverse holds ($23\%$ MLP vs.\ $5$--$6\%$ lookup). Consequently, scaling from $2\text{M}\times 96\text{d}$ ($0.86\text{ GB}$) to \luxtwo's $3\text{M}$ 8-tier table ($2.08\text{ GB}$) adds only $11$--$23\,\mu\text{s/doc}$ at 12 cores ($44 \to 37\text{ MiB/s}$ on M4~Max; $32 \to 26\text{ MiB/s}$ on EPYC).

% ---------------------------------------------------------------------------
\subsection{Single-Core Latency, Multi-Core Scaling, and Harness Details}
\label{app:single_core_scaling}

\Cref{tab:app_1t_vs_12t} compares single-core and 12-core full-document throughput on Apple M4~Max and AMD EPYC~9654. On a single core, \luxtwo roughly matches SentenceTransformers \texttt{StaticEmbedding} on M4~Max and outpaces it on EPYC. Across 12 cores, \lux scales by $6.8$--$8.8\times$ (compared to $4.0$--$4.9\times$ for \texttt{StaticEmbedding}), widening \luxtwo's lead to $1.9$--$2.5\times$.

\begin{table}[!htb]
\centering
\scriptsize
\setlength{\tabcolsep}{3.8pt}
\caption{Single-core versus 12-core document-embedding throughput in UTF-8 $\text{MiB/s}$ ($\text{docs/s}$ in parentheses) on $100{,}000$ FineWeb documents ($294.9\text{ MiB}$; $10{,}000$ / $1{,}000$ documents for \texttt{MiniLM-L6-v2} at 12 / 1 core).}
\label{tab:app_1t_vs_12t}
\begin{tabular}{@{}lcccccc@{}}
\toprule
& \multicolumn{3}{c}{\textbf{Apple M4 Max}} & \multicolumn{3}{c}{\textbf{AMD EPYC 9654 Server}} \\
\cmidrule(lr){2-4} \cmidrule(lr){5-7}
\textbf{Model} & \textbf{1 Core} & \textbf{12 Cores} & \textbf{Scaling} & \textbf{1 Core} & \textbf{12 Cores} & \textbf{Scaling} \\
\midrule
\textbf{\luxtwo ($3\text{M}$ 8-tier, $256\text{d}$)} & 4.14 (1,405) & 36.6 (12,410) & $8.83\times$ & 3.08 (1,046) & 26.2 (8,900) & $8.51\times$ \\
\luxtwo $512\text{k}$ (5-tier, $256\text{d}$) & 6.98 (2,366) & 50.1 (17,005) & $7.19\times$ & 4.38 (1,486) & 34.5 (11,702) & $7.87\times$ \\
Tuned \luxone ($2\text{M}$ $96\text{d}$, $256\text{d}$) & 5.00 (1,695) & 44.2 (14,988) & $8.84\times$ & 3.92 (1,330) & 32.1 (10,871) & $8.17\times$ \\
\luxone \texttt{@ luxical~2.0} ($192\text{d}$) & 4.22 (1,432) & 28.5 (9,663) & $6.75\times$ & 2.69 (911) & 23.6 (8,009) & $8.79\times$ \\
\midrule
\texttt{Model2Vec} (\texttt{potion-base-32M}) & 55.1 (18,694) & 653.6 (221,654) & $11.86\times$ & 48.0 (16,285) & 492.2 (166,925) & $10.25\times$ \\
\texttt{Model2Vec} (\texttt{potion-multilingual-128M}) & 6.45 (2,187) & 27.3 (9,273) & $4.24\times$ & 3.26 (1,106) & 37.2 (12,631) & $11.42\times$ \\
\texttt{StaticEmb} (\texttt{retrieval-mrl-en}, $256\text{d}$) & 4.62 (1,566) & 19.3 (6,543) & $4.18\times$ & 2.20 (747) & 10.4 (3,532) & $4.73\times$ \\
\texttt{StaticEmb} (\texttt{similarity-mrl-multi}, $256\text{d}$) & 4.42 (1,498) & 17.8 (6,033) & $4.03\times$ & 2.14 (726) & 10.4 (3,538) & $4.87\times$ \\
\midrule
\texttt{fastText} $256\text{d}$ (1 process $\to$ 12-process pool) & 15.6 (5,274) & 135.4 (45,911) & $8.71\times$ & 6.87 (2,329) & 61.2 (20,752) & $8.91\times$ \\
\texttt{MiniLM-L6-v2} ($384\text{d}$, $512$-token window) & --- & 0.89 (304) & --- & 0.07 (23.6) & 0.53 (180) & $7.62\times$ \\
\bottomrule
\end{tabular}
\end{table}

\needspace{6\baselineskip}
\para{Benchmark harness notes}
\begin{itemize}
    \item \textbf{Full-document parity:} All lexical and static encoders run with truncation disabled (\texttt{max\_length=None}) so that UTF-8 $\text{MiB/s}$ reflects full documents. By contrast, \texttt{Model2Vec}'s default \texttt{max\_length=512} would skip roughly half of FineWeb tokens and inflate nominal throughput.
    \item \textbf{\texttt{Model2Vec} runtime:} Both \cref{fig:throughput_100k,tab:app_1t_vs_12t} run \texttt{Model2Vec} via its Rust backend (\texttt{model2vec-\allowbreak rs} \texttt{v0.5.1}, used natively by \texttt{model2vec} \texttt{v0.11+}). The large speed gap between \texttt{potion-\allowbreak base-\allowbreak 32M} and \texttt{potion-\allowbreak multilingual-\allowbreak 128M} reflects their tokenizers ($30\text{k}$ ASCII WordPiece vs.\ $250\text{k}$ SentencePiece Unigram).
    \item \textbf{CPU setup and \texttt{fastText} multiprocessing:} Cloud x86-64 benchmarks run on an \texttt{AMD EPYC 9654} pinned to 12 physical cores (SMT disabled). For \texttt{fastText}, \cref{fig:throughput_100k,fig:m_head_scaling} use a 12-worker \texttt{Process\allowbreak Pool\allowbreak Executor} so that Python's GIL does not serialize multi-core execution.
    \item \textbf{$M$-classifier benchmark setup:} In \cref{fig:m_head_scaling}, \luxtwo embeds batches of $4{,}096$ documents and evaluates $M$ 2-layer ReLU MLP heads ($256 \to 384 \to 384 \to 2$). Standalone \texttt{fastText} and \texttt{scikit-learn} TF--IDF baselines run sequential passes of our FineWeb-Edu classifiers across 12 workers.
\end{itemize}

\clearpage

% ===========================================================================
% Appendix D: Benchmark Suite Details and Per-Corpus Results
% ===========================================================================
\section{Benchmark Suite Details and Per-Corpus Results}
\label{app:benchmark_details}

% ---------------------------------------------------------------------------
\subsection{Supervised Benchmark Metadata and Selection Protocol}
\label{app:cls_metadata}

\begin{itemize}
    \item \textbf{Upstream sources:} The 8 benchmarks are drawn from FineWeb-Edu (\texttt{HuggingFaceFW/}\allowbreak\texttt{fineweb-edu-}\allowbreak\texttt{llama3-}\allowbreak\texttt{annotations}; \citealp{penedo2024fineweb}), Amazon Reviews 2023 item descriptions~\citep{hou2024bridging} (Amazon Products), the arXiv abstract metadata snapshot (arXiv Subject), 10-language \texttt{HuggingFaceFW/}\allowbreak\texttt{finewiki} passages (Language~ID), 10-language \texttt{codeparrot/}\allowbreak\texttt{github-code} files (Prog.\ Language~ID), the CMU Book Summary Dataset~\citep{bamman2013new} (Book Genres), \texttt{google-research-datasets/}\allowbreak\texttt{go\_emotions} (\texttt{simplified}; \citealp{demszky2020goemotions}) (GoEmotions), and StackSample Stack Overflow questions (StackOverflow Tags).
    \item \textbf{Splits and metrics:} All 8 benchmarks (\cref{tab:app_cls_meta}) use deduplicated splits: $400\text{k}/50\text{k}/50\text{k}$ when the pool exceeds $500\text{k}$ (with article-grouped splitting on Language~ID and repository-grouped splitting on Prog.\ Language~ID), $80/10/10$ on FineWeb-Edu and Amazon Products, $70/15/15$ on GoEmotions, and $60/20/20$ on Book Genres. When constructing validation and test splits, we also group by product on Amazon Products and by user on GoEmotions to prevent leakage, and prune rare classes ($<500$ documents) on Amazon Products, Book Genres, and GoEmotions to mitigate low-sample-size noise. We use the validation split for tuning hyperparameters and multilabel decision thresholds (on a $0.01$ grid to maximize Micro-F1), and report the unweighted average of the 8 test metrics as the \textbf{classification score}.
    \item \textbf{Frozen-embedding classifier setup:} Each task fits an independent 2-hidden-layer PyTorch ReLU MLP (hidden width $384$, AdamW~\citep{paszke2019pytorch,loshchilov2019decoupled}, batch size $4{,}096$, $\text{lr} = 10^{-2}$, early-stopping patience $10$ on validation loss), reporting the mean over 3 random seeds.
    \item \textbf{Classical baselines:} Standalone \texttt{fastText} models train with \texttt{wordNgrams=2}, \texttt{bucket=500,000}, and \texttt{minCount=5}. Standalone \texttt{scikit-learn} TF--IDF linear baselines~\citep{pedregosa2011scikit} use sublinear word $1$--$2$-grams (\texttt{max\_features=100,000}, \texttt{min\_df=2}) with early-stopped SGD log-loss ($\alpha \approx 2.5\times 10^{-6}$) on the five single-label tasks ($\ge 100\text{k}$ training examples) and One-vs-Rest \texttt{LogisticRegression} ($C = 1.0$, \texttt{max\_iter=2000}) on all three multilabel tasks (Book Genres, GoEmotions, and StackOverflow Tags).
    \item \textbf{End-to-end fine-tuning protocol:} We perform end-to-end fine-tuning in two phases: Phase~1 trains the MLP classification head on frozen embeddings with validation early stopping, and Phase~2 jointly updates the full backbone (vocabulary table and dense MLP) and head with AdamW ($\text{lr}=10^{-4}$, head $\text{lr}=10^{-3}$ when $n_{\text{train}} \ge 20{,}000$; $\text{lr}=10^{-5}$, head $\text{lr}=3\times 10^{-4}$ on Book Genres), retaining Phase~2 only if it strictly beats Phase~1 on validation. Warming up the randomly initialized head before unfreezing the backbone prevents noisy early gradients from distorting pretrained representations.
\end{itemize}

\begin{table}[ht]
\centering
\footnotesize
\setlength{\tabcolsep}{6.0pt}
\caption{Supervised classification and multilabel benchmark specifications, split sizes, and evaluation metrics.}
\label{tab:app_cls_meta}
\begin{tabular}{@{}lrrrrl@{}}
\toprule
\textbf{Task} & \textbf{Labels} & \textbf{Train} & \textbf{Val} & \textbf{Test} & \textbf{Metric} \\
\midrule
FineWeb-Edu & 2 & 373,939 & 46,742 & 46,743 & Gini \\
Amazon Products & 9 & 359,916 & 44,990 & 44,990 & Macro-F1 \\
arXiv Subject & 40 & 400,000 & 50,000 & 50,000 & Macro-F1 \\
Language ID & 10 & 401,049 & 49,391 & 49,556 & Macro-F1 \\
Prog.\ Language ID & 10 & 400,049 & 49,156 & 50,781 & Macro-F1 \\
Book Genres & 16 & 5,394 & 1,767 & 1,809 & Micro-F1 \\
GoEmotions & 18 & 29,367 & 6,276 & 6,283 & Micro-F1 \\
StackOverflow Tags & 100 & 400,000 & 50,000 & 50,000 & Micro-F1 \\
\bottomrule
\end{tabular}
\end{table}

% ---------------------------------------------------------------------------
\subsection{Static-Embedding and Teacher Baselines on Supervised Classification}
\label{app:static_cls}

\Cref{tab:app_static_cls} reports per-task metrics and overall classification scores for frozen SentenceTransformers \texttt{Static\allowbreak Embedding}~\citep{aarsen2025static} (English and Multilingual models) at truncated $256\text{d}$ and $1{,}024\text{d}$ native widths ($\ell_2$-normalized) alongside \luxtwo ($256\text{d}$) and both frozen GPU transformer teachers (\texttt{Embedding\allowbreak Gemma-\allowbreak 300M} at $768\text{d}$ and \texttt{Qwen3-\allowbreak Embedding-\allowbreak 0.6B} at $1{,}024\text{d}$) under the splits and protocols in \cref{app:cls_metadata}.

\begin{table}[!htb]
\centering
\scriptsize
\setlength{\tabcolsep}{3.8pt}
\caption{Frozen-embedding classification comparison between SentenceTransformers \texttt{StaticEmbedding}, \luxtwo, and both transformer teachers. Best per row is \textbf{bold}; second best is \underline{underlined}.}
\label{tab:app_static_cls}
\begin{tabular}{@{}lccccccc@{}}
\toprule
& \multicolumn{2}{c}{\textbf{\texttt{StaticEmb} EN}} & \multicolumn{2}{c}{\textbf{\texttt{StaticEmb} Multi}} & \textbf{\luxtwo} & \textbf{\texttt{Gemma}} & \textbf{\texttt{Qwen3}} \\
\cmidrule(lr){2-3} \cmidrule(lr){4-5} \cmidrule(lr){6-6} \cmidrule(lr){7-8}
\textbf{Task} & \textbf{256d} & \textbf{1024d} & \textbf{256d} & \textbf{1024d} & \textbf{256d} & \textbf{768d} & \textbf{1024d} \\
\midrule
Binarized FineWeb-Edu (2) & 0.838 & 0.854 & 0.842 & 0.856 & 0.910 & \textbf{0.920} & \underline{0.913} \\
Amazon Products (9) & 0.655 & 0.693 & 0.668 & \underline{0.696} & 0.689 & \textbf{0.718} & 0.683 \\
arXiv Subject (40) & 0.665 & 0.710 & 0.652 & 0.704 & 0.729 & \underline{0.756} & \textbf{0.764} \\
Language ID (10) & 0.985 & \underline{0.989} & 0.925 & 0.963 & 0.988 & \textbf{0.996} & 0.986 \\
Prog.\ Language ID (10) & 0.895 & 0.940 & 0.938 & 0.955 & \textbf{0.974} & 0.964 & \textbf{0.974} \\
Book Genres (16, multi-label) & 0.653 & 0.661 & 0.636 & 0.654 & 0.671 & \textbf{0.700} & \underline{0.680} \\
GoEmotions (18, multi-label) & 0.502 & 0.525 & 0.521 & \underline{0.533} & 0.486 & \textbf{0.564} & 0.525 \\
StackOverflow Tags (100, multi-label) & 0.600 & 0.648 & 0.613 & 0.649 & 0.696 & \textbf{0.729} & \underline{0.723} \\
\midrule
\textbf{Classification Score} & 0.724 & 0.753 & 0.724 & 0.751 & 0.768 & \textbf{0.793} & \underline{0.781} \\
\bottomrule
\end{tabular}
\end{table}

% ---------------------------------------------------------------------------
\subsection{Frozen Embeddings vs.\ End-to-End Fine-Tuning}
\label{app:ft_cls}

Although \luxpkg's primary deployment pattern shares one frozen embedding pass across $M$ concurrent classification heads, teams operating a single high-volume classifier can also fine-tune the embedding backbone end-to-end at unchanged serving cost. \Cref{tab:app_ft_cls} compares per-task performance and overall classification scores between frozen embeddings and end-to-end fine-tuning across \texttt{Model2Vec} (\texttt{potion-base-32M} and \texttt{potion-multi-128M}~\citep{minish2026classifiers}), \luxone, and \luxtwo.

\begin{table}[!htb]
\centering
\scriptsize
\setlength{\tabcolsep}{3.4pt}
\caption{Frozen embeddings vs.\ end-to-end fine-tuning across all 8 classification benchmarks and overall \textbf{Classification Score}. Best per row is \textbf{bold}; second best is \underline{underlined}.}
\label{tab:app_ft_cls}
\begin{tabular}{@{}lcccccccc@{}}
\toprule
& \multicolumn{2}{c}{\textbf{\texttt{potion-base-32M}}} & \multicolumn{2}{c}{\textbf{\texttt{potion-multi-128M}}} & \multicolumn{2}{c}{\textbf{\luxone}} & \multicolumn{2}{c}{\textbf{\luxtwo}} \\
\cmidrule(lr){2-3} \cmidrule(lr){4-5} \cmidrule(lr){6-7} \cmidrule(lr){8-9}
\textbf{Task} & \textbf{Frozen} & \textbf{Fine-Tuned} & \textbf{Frozen} & \textbf{Fine-Tuned} & \textbf{Frozen} & \textbf{Fine-Tuned} & \textbf{Frozen} & \textbf{Fine-Tuned} \\
\midrule
Binarized FineWeb-Edu (2) & 0.877 & 0.884 & 0.871 & 0.876 & 0.899 & 0.903 & \underline{0.910} & \textbf{0.913} \\
Amazon Products (9) & 0.700 & 0.711 & 0.663 & 0.702 & 0.673 & \underline{0.717} & 0.689 & \textbf{0.736} \\
arXiv Subject (40) & 0.714 & \textbf{0.749} & 0.663 & 0.745 & 0.642 & 0.688 & 0.729 & \underline{0.747} \\
Language ID (10) & 0.989 & \underline{0.993} & 0.975 & \textbf{0.994} & 0.974 & 0.986 & 0.988 & \underline{0.993} \\
Prog.\ Language ID (10) & 0.943 & 0.958 & 0.919 & 0.962 & 0.897 & 0.952 & \underline{0.974} & \textbf{0.979} \\
Book Genres (16, multi-label) & 0.664 & 0.669 & 0.653 & 0.662 & 0.664 & 0.667 & \underline{0.671} & \textbf{0.673} \\
GoEmotions (18, multi-label) & \underline{0.533} & \textbf{0.547} & 0.499 & 0.519 & 0.429 & 0.440 & 0.486 & 0.508 \\
StackOverflow Tags (100, multi-label) & 0.655 & 0.681 & 0.610 & 0.679 & 0.634 & 0.666 & \underline{0.696} & \textbf{0.706} \\
\midrule
\textbf{Classification Score} & 0.759 & \underline{0.774} & 0.732 & 0.767 & 0.727 & 0.752 & 0.768 & \textbf{0.782} \\
\bottomrule
\end{tabular}
\end{table}

\FloatBarrier
% ---------------------------------------------------------------------------
\subsection{Sample-Efficiency Protocol and Full 12-Model Results}
\label{app:sample_efficiency}

For \cref{sec:eval_jev,fig:sample_efficiency}, each budget $N \in \{64, 250, 500, 1\text{k}, 2.5\text{k}, 10\text{k}\}$ uses three nested stratified subsets per random seed so that every model sees identical training examples and increasing $N$ strictly adds data. Validation selection uses a shared $5\text{k}$ slice at $N \le 10\text{k}$, while test metrics always score $100\%$ of the test split against the full label set (missing tail classes count as misses). For $N < 4{,}096$, MLP heads train with $\text{lr}=3\times 10^{-3}$, up to $200$ epochs, and patience $15$ to prevent premature early stopping. \Cref{tab:app_sample_efficiency,tab:app_sample_efficiency_extra} report mean test scores across all 12 models alongside the full-split ($N_{\text{max}}$) anchors from \cref{tab:cls_main,tab:app_ft_cls}.

\begin{table}[!htb]
\centering
\fontsize{6.6}{8.0}\selectfont
\setlength{\tabcolsep}{3.6pt}
\caption{Mean held-out test performance across 3 nested random seeds from $N = 64$ to $10{,}000$ plus the full training split ($N_{\text{max}}$) across all 12 evaluated models on FineWeb-Edu, arXiv Subject, and StackOverflow Tags. Best per $(N, \text{task})$ column is \textbf{bold}; second best is \underline{underlined}.}
\label{tab:app_sample_efficiency}
\begin{tabular}{@{}llccccccc@{}}
\toprule
\textbf{Task} & \textbf{Model} & $\boldsymbol{64}$ & $\boldsymbol{250}$ & $\boldsymbol{500}$ & $\boldsymbol{1\text{k}}$ & $\boldsymbol{2.5\text{k}}$ & $\boldsymbol{10\text{k}}$ & $\boldsymbol{N_{\text{max}}}$ \\
\midrule
\multirow{12}{*}{\shortstack[l]{\textbf{FineWeb-Edu}\\(Gini $\uparrow$,\\$N_{\text{max}}\!=\!374\text{k}$)}}
 & \texttt{scikit-learn} TF--IDF Linear & 0.400 & 0.563 & 0.624 & 0.688 & 0.744 & 0.795 & 0.867 \\
 & \texttt{fastText} & 0.210 & 0.477 & 0.578 & 0.642 & 0.720 & 0.782 & 0.867 \\
 & \texttt{StaticEmb} EN ($256\text{d}$, frozen) & 0.299 & 0.505 & 0.646 & 0.680 & 0.718 & 0.764 & 0.838 \\
 & \texttt{StaticEmb} Multi ($256\text{d}$, frozen) & 0.324 & 0.585 & 0.638 & 0.668 & 0.707 & 0.747 & 0.842 \\
 & \texttt{Model2Vec} (\texttt{potion-multi-128M}, frozen) & \textbf{0.465} & 0.636 & 0.685 & 0.728 & 0.768 & 0.810 & 0.871 \\
 & \texttt{Model2Vec} (\texttt{potion-multi-128M}, fine-tuned) & 0.048 & 0.265 & 0.705 & 0.743 & 0.768 & 0.802 & 0.876 \\
 & \texttt{Model2Vec} (\texttt{potion-base-32M}, frozen) & 0.209 & 0.617 & 0.682 & 0.731 & 0.775 & 0.819 & 0.877 \\
 & \texttt{Model2Vec} (\texttt{potion-base-32M}, fine-tuned) & 0.065 & 0.148 & 0.694 & 0.736 & 0.786 & 0.814 & 0.884 \\
 & \luxone ($192\text{d}$, frozen) & 0.334 & 0.662 & 0.736 & 0.785 & 0.830 & 0.865 & 0.899 \\
 & \luxone ($192\text{d}$, fine-tuned) & 0.395 & 0.663 & 0.737 & 0.786 & 0.831 & 0.865 & 0.903 \\
 & \luxtwo ($256\text{d}$, frozen) & 0.392 & \underline{0.680} & \underline{0.746} & \underline{0.788} & \underline{0.842} & \underline{0.876} & \underline{0.910} \\
 & \textbf{\luxtwo ($256\text{d}$, fine-tuned)} & \underline{0.461} & \textbf{0.685} & \textbf{0.750} & \textbf{0.793} & \textbf{0.843} & \textbf{0.877} & \textbf{0.913} \\
\midrule
\multirow{12}{*}{\shortstack[l]{\textbf{arXiv Subject}\\(40-way F1 $\uparrow$,\\$N_{\text{max}}\!=\!400\text{k}$)}}
 & \texttt{scikit-learn} TF--IDF Linear & 0.095 & 0.196 & 0.290 & 0.411 & 0.540 & 0.658 & \textbf{0.754} \\
 & \texttt{fastText} & 0.013 & 0.037 & 0.091 & 0.200 & 0.277 & 0.559 & 0.740 \\
 & \texttt{StaticEmb} EN ($256\text{d}$, frozen) & 0.126 & 0.269 & 0.316 & 0.380 & 0.476 & 0.556 & 0.665 \\
 & \texttt{StaticEmb} Multi ($256\text{d}$, frozen) & 0.103 & 0.220 & 0.236 & 0.327 & 0.430 & 0.524 & 0.652 \\
 & \texttt{Model2Vec} (\texttt{potion-multi-128M}, frozen) & 0.099 & 0.226 & 0.292 & 0.363 & 0.451 & 0.537 & 0.663 \\
 & \texttt{Model2Vec} (\texttt{potion-multi-128M}, fine-tuned) & 0.019 & 0.293 & 0.397 & 0.474 & 0.547 & 0.627 & 0.745 \\
 & \texttt{Model2Vec} (\texttt{potion-base-32M}, frozen) & 0.142 & 0.298 & 0.377 & 0.448 & 0.523 & 0.606 & 0.714 \\
 & \texttt{Model2Vec} (\texttt{potion-base-32M}, fine-tuned) & 0.046 & 0.344 & 0.438 & 0.514 & 0.570 & 0.644 & \underline{0.749} \\
 & \luxone ($192\text{d}$, frozen) & 0.171 & 0.280 & 0.347 & 0.414 & 0.484 & 0.547 & 0.642 \\
 & \luxone ($192\text{d}$, fine-tuned) & 0.170 & 0.302 & 0.357 & 0.427 & 0.491 & 0.561 & 0.688 \\
 & \luxtwo ($256\text{d}$, frozen) & \underline{0.318} & \underline{0.453} & \underline{0.532} & \underline{0.567} & \underline{0.621} & \underline{0.666} & 0.729 \\
 & \textbf{\luxtwo ($256\text{d}$, fine-tuned)} & \textbf{0.322} & \textbf{0.483} & \textbf{0.540} & \textbf{0.577} & \textbf{0.625} & \textbf{0.673} & 0.747 \\
\midrule
\multirow{12}{*}{\shortstack[l]{\textbf{StackOverflow}\\(100-tag F1 $\uparrow$,\\$N_{\text{max}}\!=\!400\text{k}$)}}
 & \texttt{scikit-learn} TF--IDF Linear & 0.214 & 0.329 & 0.385 & 0.437 & 0.501 & 0.573 & 0.654 \\
 & \texttt{fastText} & 0.119 & 0.180 & 0.229 & 0.279 & 0.367 & 0.479 & 0.646 \\
 & \texttt{StaticEmb} EN ($256\text{d}$, frozen) & 0.168 & 0.272 & 0.322 & 0.360 & 0.413 & 0.487 & 0.600 \\
 & \texttt{StaticEmb} Multi ($256\text{d}$, frozen) & 0.203 & 0.320 & 0.364 & 0.395 & 0.444 & 0.510 & 0.613 \\
 & \texttt{Model2Vec} (\texttt{potion-multi-128M}, frozen) & 0.191 & 0.301 & 0.346 & 0.385 & 0.440 & 0.506 & 0.610 \\
 & \texttt{Model2Vec} (\texttt{potion-multi-128M}, fine-tuned) & 0.062 & 0.046 & 0.035 & 0.231 & 0.451 & 0.520 & 0.679 \\
 & \texttt{Model2Vec} (\texttt{potion-base-32M}, frozen) & 0.192 & 0.324 & 0.375 & 0.426 & 0.483 & 0.554 & 0.655 \\
 & \texttt{Model2Vec} (\texttt{potion-base-32M}, fine-tuned) & 0.057 & 0.038 & 0.036 & 0.375 & 0.493 & 0.549 & 0.681 \\
 & \luxone ($192\text{d}$, frozen) & 0.280 & 0.402 & 0.447 & 0.485 & 0.530 & 0.582 & 0.634 \\
 & \luxone ($192\text{d}$, fine-tuned) & 0.280 & 0.404 & 0.449 & 0.488 & 0.531 & 0.585 & 0.666 \\
 & \luxtwo ($256\text{d}$, frozen) & \underline{0.338} & \underline{0.473} & \underline{0.519} & \underline{0.557} & \underline{0.601} & \underline{0.651} & \underline{0.696} \\
 & \textbf{\luxtwo ($256\text{d}$, fine-tuned)} & \textbf{0.339} & \textbf{0.475} & \textbf{0.522} & \textbf{0.559} & \textbf{0.605} & \textbf{0.652} & \textbf{0.706} \\
\bottomrule
\end{tabular}
\end{table}

\begin{table}[!htb]
\centering
\fontsize{6.6}{8.0}\selectfont
\setlength{\tabcolsep}{3.6pt}
\caption{Additional sample-efficiency results across Programming Language ID, Amazon Products, and GoEmotions (mean over 3 nested random seeds). Best per $(N, \text{task})$ column is \textbf{bold}; second best is \underline{underlined}.}
\label{tab:app_sample_efficiency_extra}
\begin{tabular}{@{}llccccccc@{}}
\toprule
\textbf{Task} & \textbf{Model} & $\boldsymbol{64}$ & $\boldsymbol{250}$ & $\boldsymbol{500}$ & $\boldsymbol{1\text{k}}$ & $\boldsymbol{2.5\text{k}}$ & $\boldsymbol{10\text{k}}$ & $\boldsymbol{N_{\text{max}}}$ \\
\midrule
\multirow{12}{*}{\shortstack[l]{\textbf{Prog.\ Lang.\ ID}\\(10-way F1 $\uparrow$,\\$N_{\text{max}}\!=\!400\text{k}$)}}
 & \texttt{scikit-learn} TF--IDF Linear & 0.677 & 0.840 & 0.873 & 0.905 & 0.926 & 0.947 & 0.967 \\
 & \texttt{fastText} & 0.264 & 0.822 & 0.866 & 0.895 & 0.918 & 0.948 & \underline{0.977} \\
 & \texttt{StaticEmb} EN ($256\text{d}$, frozen) & 0.475 & 0.643 & 0.707 & 0.743 & 0.781 & 0.819 & 0.895 \\
 & \texttt{StaticEmb} Multi ($256\text{d}$, frozen) & 0.569 & 0.740 & 0.793 & 0.821 & 0.855 & 0.887 & 0.938 \\
 & \texttt{Model2Vec} (\texttt{potion-multi-128M}, frozen) & 0.497 & 0.668 & 0.726 & 0.772 & 0.809 & 0.846 & 0.919 \\
 & \texttt{Model2Vec} (\texttt{potion-multi-128M}, fine-tuned) & 0.443 & 0.771 & 0.827 & 0.873 & 0.903 & 0.926 & 0.962 \\
 & \texttt{Model2Vec} (\texttt{potion-base-32M}, frozen) & 0.537 & 0.727 & 0.784 & 0.821 & 0.860 & 0.894 & 0.943 \\
 & \texttt{Model2Vec} (\texttt{potion-base-32M}, fine-tuned) & 0.570 & 0.766 & 0.815 & 0.859 & 0.891 & 0.918 & 0.958 \\
 & \luxone ($192\text{d}$, frozen) & 0.583 & 0.712 & 0.749 & 0.787 & 0.813 & 0.842 & 0.897 \\
 & \luxone ($192\text{d}$, fine-tuned) & 0.594 & 0.725 & 0.765 & 0.798 & 0.827 & 0.872 & 0.952 \\
 & \luxtwo ($256\text{d}$, frozen) & \underline{0.856} & \underline{0.925} & \underline{0.937} & \underline{0.944} & \textbf{0.954} & \underline{0.963} & 0.974 \\
 & \textbf{\luxtwo ($256\text{d}$, fine-tuned)} & \textbf{0.872} & \textbf{0.928} & \textbf{0.939} & \textbf{0.950} & \textbf{0.954} & \textbf{0.966} & \textbf{0.979} \\
\midrule
\multirow{12}{*}{\shortstack[l]{\textbf{Amazon Prod.}\\(9-way F1 $\uparrow$,\\$N_{\text{max}}\!=\!360\text{k}$)}}
 & \texttt{scikit-learn} TF--IDF Linear & 0.190 & 0.259 & 0.324 & 0.395 & 0.506 & \underline{0.626} & 0.704 \\
 & \texttt{fastText} & 0.166 & 0.217 & 0.311 & 0.388 & 0.462 & 0.600 & \textbf{0.748} \\
 & \texttt{StaticEmb} EN ($256\text{d}$, frozen) & 0.207 & 0.321 & 0.373 & 0.405 & 0.471 & 0.522 & 0.655 \\
 & \texttt{StaticEmb} Multi ($256\text{d}$, frozen) & 0.210 & 0.354 & 0.389 & 0.455 & 0.498 & 0.545 & 0.668 \\
 & \texttt{Model2Vec} (\texttt{potion-multi-128M}, frozen) & 0.308 & 0.383 & 0.455 & 0.472 & 0.503 & 0.536 & 0.663 \\
 & \texttt{Model2Vec} (\texttt{potion-multi-128M}, fine-tuned) & 0.133 & 0.387 & 0.467 & 0.515 & 0.559 & 0.584 & 0.702 \\
 & \texttt{Model2Vec} (\texttt{potion-base-32M}, frozen) & \textbf{0.342} & 0.407 & 0.454 & 0.506 & \underline{0.561} & 0.599 & 0.700 \\
 & \texttt{Model2Vec} (\texttt{potion-base-32M}, fine-tuned) & 0.271 & \textbf{0.427} & \textbf{0.518} & \textbf{0.552} & \textbf{0.587} & 0.619 & 0.711 \\
 & \luxone ($192\text{d}$, frozen) & \underline{0.325} & 0.410 & 0.456 & 0.504 & 0.534 & 0.574 & 0.673 \\
 & \luxone ($192\text{d}$, fine-tuned) & \underline{0.325} & \underline{0.413} & 0.464 & 0.505 & 0.534 & 0.586 & 0.717 \\
 & \luxtwo ($256\text{d}$, frozen) & 0.289 & 0.406 & 0.499 & \underline{0.524} & 0.546 & 0.595 & 0.689 \\
 & \textbf{\luxtwo ($256\text{d}$, fine-tuned)} & 0.289 & 0.408 & \underline{0.501} & 0.522 & 0.560 & \textbf{0.632} & \underline{0.736} \\
\midrule
\multirow{12}{*}{\shortstack[l]{\textbf{GoEmotions}\\(18-tag F1 $\uparrow$,\\$N_{\text{max}}\!=\!29.4\text{k}$)}}
 & \texttt{scikit-learn} TF--IDF Linear & 0.317 & 0.357 & 0.385 & 0.413 & 0.457 & 0.507 & 0.530 \\
 & \texttt{fastText} & 0.315 & 0.313 & 0.331 & 0.364 & 0.409 & 0.477 & 0.516 \\
 & \texttt{StaticEmb} EN ($256\text{d}$, frozen) & 0.305 & 0.351 & 0.390 & 0.420 & 0.445 & 0.485 & 0.502 \\
 & \texttt{StaticEmb} Multi ($256\text{d}$, frozen) & 0.314 & \underline{0.366} & 0.405 & 0.432 & 0.468 & 0.504 & 0.521 \\
 & \texttt{Model2Vec} (\texttt{potion-multi-128M}, frozen) & 0.301 & 0.347 & 0.379 & 0.406 & 0.436 & 0.477 & 0.499 \\
 & \texttt{Model2Vec} (\texttt{potion-multi-128M}, fine-tuned) & 0.143 & 0.286 & 0.365 & 0.395 & 0.420 & 0.470 & 0.519 \\
 & \texttt{Model2Vec} (\texttt{potion-base-32M}, frozen) & 0.307 & \textbf{0.371} & \underline{0.410} & \underline{0.439} & \underline{0.473} & \underline{0.513} & \underline{0.533} \\
 & \texttt{Model2Vec} (\texttt{potion-base-32M}, fine-tuned) & 0.154 & 0.339 & \textbf{0.417} & \textbf{0.448} & \textbf{0.488} & \textbf{0.523} & \textbf{0.547} \\
 & \luxone ($192\text{d}$, frozen) & 0.317 & 0.338 & 0.361 & 0.372 & 0.400 & 0.424 & 0.429 \\
 & \luxone ($192\text{d}$, fine-tuned) & 0.317 & 0.340 & 0.363 & 0.375 & 0.403 & 0.427 & 0.440 \\
 & \luxtwo ($256\text{d}$, frozen) & \underline{0.320} & 0.353 & 0.382 & 0.404 & 0.433 & 0.473 & 0.486 \\
 & \textbf{\luxtwo ($256\text{d}$, fine-tuned)} & \textbf{0.321} & 0.355 & 0.385 & 0.406 & 0.438 & 0.481 & 0.508 \\
\bottomrule
\end{tabular}
\end{table}

\clearpage
% ---------------------------------------------------------------------------
\subsection{Per-Corpus Paired Document Matching Results}
\label{app:per_task_split}

\begin{figure}[!htb]
\centering
\includegraphics[width=\linewidth]{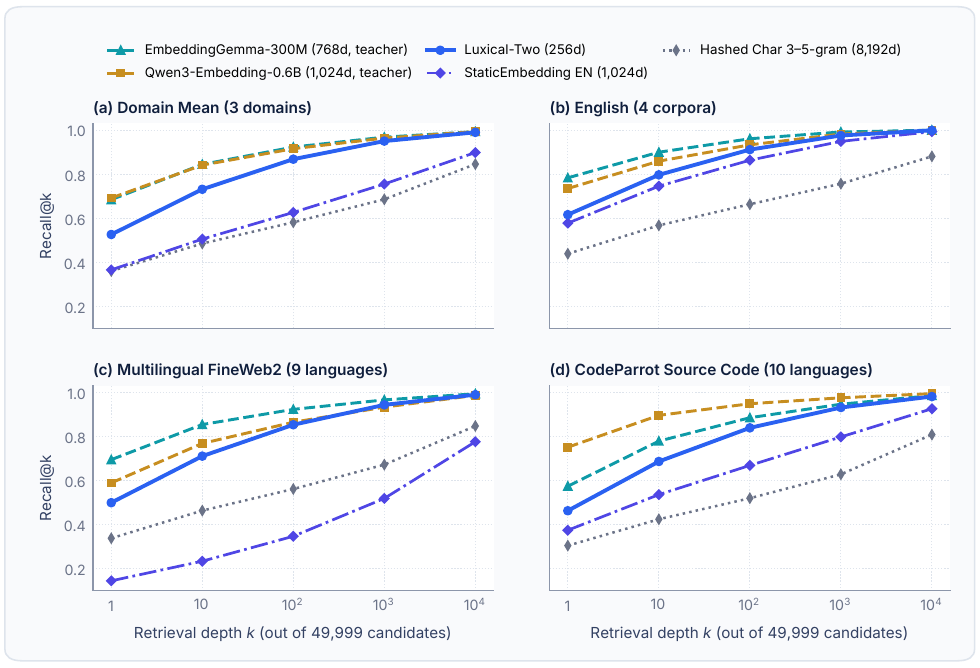}
\caption{Paired document matching Recall@$k$ as a function of retrieval depth $k \in \{1, 10, 10^2, 10^3, 10^4\}$ across Domain Mean and each subdomain (English, Multilingual FineWeb2, and CodeParrot Source Code).}
\label{fig:pdm_recall_depth}
\end{figure}

\Cref{fig:pdm_recall_depth} plots paired document matching Recall@$k$ across retrieval depths $k \in \{1, 10, 10^2, 10^3, 10^4\}$ (out of $49{,}999$ candidates) for \luxtwo, \texttt{StaticEmbedding} (\texttt{retrieval-mrl-en}, $1{,}024\text{d}$), untrained character hashing, and both transformer teachers; \cref{tab:app_split_retrieval} reports the full 23-corpus Recall@10 breakdown. As $k$ increases from $1$ to $10^3$, \luxtwo narrows the Domain Mean gap to the teachers (\texttt{EmbeddingGemma} / \texttt{Qwen3}) from $15.8$--$16.6\text{ pp}$ at Recall@1 ($0.526$ vs.\ $0.684$ / $0.692$) to $4.8$--$5.5\text{ pp}$ at Recall@100 ($0.868$ vs.\ $0.923$ / $0.916$) and $1.4$--$1.8\text{ pp}$ at Recall@1000 ($0.950$ vs.\ $0.968$ / $0.964$), while \texttt{StaticEmbedding} English ($0.755$ at Recall@1000, collapsing on Multilingual) and untrained character hashing ($0.686$) remain far behind.

\begin{table}[!htb]
\centering
\scriptsize
\setlength{\tabcolsep}{2.2pt}
\caption{Per-corpus paired document matching Recall@10 ($25{,}000$ bisected documents per corpus), comparing hashed character $3$--$5$-grams ($8{,}192\text{d}$), \texttt{Model2Vec}, native $1{,}024\text{d}$ SentenceTransformers \texttt{StaticEmbedding}, \luxone, \luxtwo, and both transformer teachers. Best per row is \textbf{bold}; second best is \underline{underlined}.}
\label{tab:app_split_retrieval}
\begin{tabular}{@{}llccccccccc@{}}
\toprule
\textbf{Corpus} & \textbf{Domain} & \textbf{Char} & \shortstack{\textbf{\texttt{potion}}\\\textbf{\texttt{32M}}} & \shortstack{\textbf{\texttt{potion}}\\\textbf{\texttt{128M}}} & \shortstack{\textbf{\texttt{Static}}\\\textbf{EN}} & \shortstack{\textbf{\texttt{Static}}\\\textbf{Multi}} & \textbf{\luxone} & \textbf{\luxtwo} & \textbf{\texttt{Gemma}} & \textbf{\texttt{Qwen3}} \\
\midrule
FineWeb EN & English & 0.504 & 0.696 & 0.619 & 0.754 & 0.642 & 0.816 & 0.861 & \textbf{0.946} & \underline{0.882} \\
FinePDFs EN & English & 0.618 & 0.701 & 0.654 & 0.783 & 0.658 & 0.814 & 0.870 & \textbf{0.957} & \underline{0.900} \\
Wikipedia EN & English & 0.351 & 0.470 & 0.395 & 0.594 & 0.391 & 0.491 & 0.576 & \textbf{0.738} & \underline{0.686} \\
peS2o & English & 0.796 & 0.791 & 0.677 & 0.852 & 0.711 & 0.787 & 0.881 & \underline{0.958} & \textbf{0.969} \\
\emph{English Mean} & \emph{EN} & \emph{0.568} & \emph{0.664} & \emph{0.586} & \emph{0.746} & \emph{0.601} & \emph{0.727} & \emph{0.797} & \emph{\textbf{0.900}} & \emph{\underline{0.859}} \\
\midrule
FineWeb2 German & Multi & 0.435 & 0.202 & 0.520 & 0.230 & 0.550 & 0.379 & 0.749 & \textbf{0.894} & \underline{0.806} \\
FineWeb2 Spanish & Multi & 0.451 & 0.229 & 0.564 & 0.247 & 0.573 & 0.417 & 0.778 & \textbf{0.913} & \underline{0.839} \\
FineWeb2 French & Multi & 0.432 & 0.235 & 0.512 & 0.257 & 0.557 & 0.440 & 0.758 & \textbf{0.898} & \underline{0.817} \\
FineWeb2 Portuguese & Multi & 0.479 & 0.233 & 0.545 & 0.270 & 0.566 & 0.378 & 0.740 & \textbf{0.891} & \underline{0.819} \\
FineWeb2 Russian & Multi & 0.534 & 0.148 & 0.571 & 0.217 & 0.583 & 0.289 & 0.750 & \textbf{0.867} & \underline{0.819} \\
FineWeb2 Chinese & Multi & 0.314 & 0.226 & 0.378 & 0.210 & 0.439 & 0.159 & \underline{0.526} & \textbf{0.607} & 0.424 \\
FineWeb2 Japanese & Multi & 0.350 & 0.221 & 0.565 & 0.301 & 0.585 & 0.232 & 0.736 & \textbf{0.848} & \underline{0.793} \\
FineWeb2 Arabic & Multi & 0.525 & 0.142 & 0.556 & 0.182 & 0.540 & 0.206 & 0.709 & \textbf{0.888} & \underline{0.815} \\
FineWeb2 Hindi & Multi & 0.653 & 0.128 & 0.597 & 0.191 & 0.518 & 0.164 & 0.651 & \textbf{0.883} & \underline{0.785} \\
\emph{Multilingual Mean} & \emph{Multi} & \emph{0.464} & \emph{0.196} & \emph{0.534} & \emph{0.234} & \emph{0.546} & \emph{0.296} & \emph{0.711} & \emph{\textbf{0.854}} & \emph{\underline{0.768}} \\
\midrule
CodeParrot Python & Code & 0.392 & 0.517 & 0.490 & 0.556 & 0.486 & 0.461 & 0.735 & \underline{0.874} & \textbf{0.909} \\
CodeParrot JavaScript & Code & 0.509 & 0.562 & 0.539 & 0.608 & 0.532 & 0.521 & 0.737 & \underline{0.830} & \textbf{0.901} \\
CodeParrot TypeScript & Code & 0.472 & 0.543 & 0.514 & 0.594 & 0.484 & 0.462 & 0.715 & \underline{0.770} & \textbf{0.925} \\
CodeParrot Java & Code & 0.308 & 0.347 & 0.303 & 0.396 & 0.307 & 0.250 & 0.686 & \underline{0.829} & \textbf{0.912} \\
CodeParrot C++ & Code & 0.419 & 0.527 & 0.506 & 0.587 & 0.438 & 0.471 & 0.722 & \underline{0.812} & \textbf{0.918} \\
CodeParrot C\# & Code & 0.317 & 0.415 & 0.385 & 0.459 & 0.366 & 0.388 & \underline{0.619} & 0.586 & \textbf{0.824} \\
CodeParrot C & Code & 0.453 & 0.553 & 0.521 & 0.600 & 0.485 & 0.470 & 0.666 & \underline{0.774} & \textbf{0.906} \\
CodeParrot Go & Code & 0.577 & 0.523 & 0.493 & 0.570 & 0.487 & 0.491 & 0.695 & \underline{0.802} & \textbf{0.917} \\
CodeParrot Rust & Code & 0.424 & 0.549 & 0.511 & 0.581 & 0.424 & 0.497 & 0.706 & \underline{0.788} & \textbf{0.896} \\
CodeParrot PHP & Code & 0.373 & 0.400 & 0.361 & 0.411 & 0.360 & 0.367 & 0.586 & \underline{0.725} & \textbf{0.851} \\
\emph{Code Mean} & \emph{Code} & \emph{0.424} & \emph{0.494} & \emph{0.462} & \emph{0.536} & \emph{0.437} & \emph{0.438} & \emph{0.687} & \emph{\underline{0.779}} & \emph{\textbf{0.896}} \\
\midrule
\textbf{Domain Mean} & \textbf{Mean} & 0.485 & 0.451 & 0.528 & 0.505 & 0.528 & 0.487 & 0.731 & \textbf{0.844} & \underline{0.841} \\
\bottomrule
\end{tabular}
\end{table}

\end{document}